%% file: iclr_revised.tex
\documentclass{article} 
\usepackage{iclr2027_conference,times}
\input{math_commands.tex}

\usepackage{hyperref}
\usepackage{url}
\usepackage{graphicx} 
\usepackage{wrapfig}
\usepackage{booktabs}
\usepackage{subcaption}
\usepackage[table]{xcolor}
\definecolor{gaingreen}{RGB}{0,120,70}
\newcommand{\up}[1]{\textcolor{gaingreen}{\scriptsize$\uparrow$#1}}
\title{Quality Signal Is Already There: Training-Free Cross-Domain IQA by Amplifying latent Quality Direction in Frozen CLIP}

\iclrfinalcopy

\author{%
\textbf{Yu Li$^{1,2,\ast}$, Yukang Ding$^{2,\ast,\ddagger}$,
Zhengran Shen$^{1}$, Puchao Zhou$^{1}$, Yachun Mi$^{1}$}\\
\textbf{Ying Chen$^{2}$, Shaohui Liu$^{1,\dagger}$}\\
$^{1}$Harbin Institute of Technology,
$^{2}$Alibaba Group\\
{\small $^{\ast}$Equal contribution.\quad
$^{\ddagger}$Project lead.\quad
$^{\dagger}$Corresponding author.}
}

\begin{document}

\maketitle

\lhead{Preprint}

\begin{abstract}
Cross-domain image quality assessment (CD-IQA) typically requires collecting target-domain images, aligning source and target distributions, and retraining a model whenever the deployment domain changes. Frozen contrastive vision--language models such as CLIP provide a training-free alternative, but their semantic-dominant representations are relatively insensitive to perceptual quality variations. By probing frozen CLIP across heterogeneous IQA datasets, we find that independently estimated quality directions exhibit non-random alignment and concentrate in a few common components, while the associated quality signal occupies only a small fraction of the overall feature energy. Perceptual quality is therefore latent rather than absent: transferable quality structure is already encoded in CLIP, but is underweighted in its default similarity space. This partial cross-domain commonality further suggests that a direction instantiated from an accessible synthetic source can serve as a transferable prior for strengthening quality-related components in unseen domains, without reproducing each target distribution. Based on this observation, we introduce a simple quality-directional feature amplification framework. A source-instantiated quality direction is constructed by contrasting high and low quality feature centroids, either using subjective ratings when available or, notably, without MOS by ranking synthetic distortions according to their affinity to pristine references. At inference, we amplify both the image-text feature using this source-derived quality prior before the standard cosine-similarity readout. The resulting method requires no target-domain data, parameter optimization, or additional network modules. Despite being training-free, it remains competitive with trained conventional cross-domain and VLM-based IQA methods, while consistently improving the frozen CLIP baseline across synthetic, held-out algorithmic, authentic, and AIGC quality benchmarks. Further analyses show that amplification strengthens distortion sensitivity and quality discrimination while largely retaining CLIP's semantic organization. The core code can be found in \href{https://github.com/Hitly3015/QDA-IQA}{https://github.com/Hitly3015/QDA-IQA}.
\end{abstract}

\section{Introduction}
\label{sec:introduction}

With the rapid growth of social media and computational imaging, visual content is continuously captured, compressed, enhanced, restored, and generated before reaching users. Reliable image quality assessment (IQA) is therefore essential for monitoring visual content, optimizing processing systems, and maintaining perceptual experience. In most practical scenarios, a pristine reference is unavailable, making blind IQA (BIQA) the more broadly applicable formulation. Yet most learning-based BIQA methods are developed under an intra-domain protocol, where training and test images share similar contents and distortion distributions ~\cite{dbcnn,HyperIQA,musiq,yang2022maniqa}. Extending such predictors to a new domain often entails new subjective annotations and dataset-specific score processing or model fitting. Because subjective studies are costly and time-consuming, repeatedly rebuilding an evaluator for every emerging image domain is difficult to sustain~\cite{ofbiqa,syndriqa}.

\begin{figure*}[t]
    \centering
    \includegraphics[width=\textwidth]{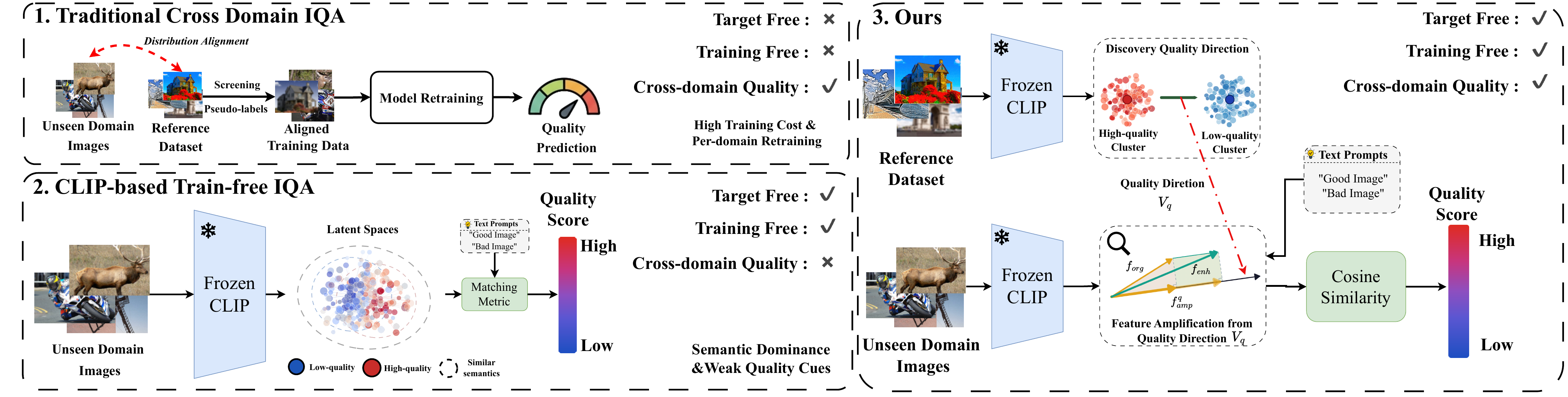}
    \caption{Motivation of proposed method. Existing cross-domain IQA methods adapt a trained evaluator to target distributions, whereas direct frozen-CLIP inference avoids retraining but underweights perceptual quality. We instead use an accessible synthetic source to expose a transferable quality direction in frozen CLIP and amplify it for target-data-free inference.}
    \label{fig:motivation}
\end{figure*}

Cross-domain IQA~\cite{dann,styleam,dgqa,gdciqa} seeks to reduce this dependence by transferring quality knowledge from an accessible source domain to previously unseen targets. Synthetic distortion data provide a natural source: pristine images can be degraded at scale using predefined distortion types and severity levels, yielding inexpensive samples with explicit quality structure. The goal is to exploit this controllable source and generalize to less accessible domains, including authentic camera images, algorithmically processed images, and AIGC content. This synthetic-to-unseen-domain setting is practically appealing but technically challenging. Synthetic samples cover only predefined degradation processes, and their limited reference content and redundant distortion combinations can induce discrete, distortion-dependent feature clusters that transfer poorly beyond the source distribution~\cite{syndriqa}.

As illustrated in Figure~\ref{fig:motivation}, conventional cross-domain IQA methods typically rely on one or more target-aware operations, such as source-data selection, distribution alignment, pseudo-label construction, or model adaptation~\cite{dgqa}. Such procedures can be effective, but the matching-and-training cycle must be repeated when the target distribution changes. Well pretrained models such as CLIP~\cite{clip} offer a natural alternative. Their large-scale pretraining supports direct transfer across visual domains, while antonym prompts such as ``good image'' and ``bad image'' enable quality prediction without updating the model~\cite{clipiqa}. However, CLIP is optimized primarily for high-level semantic alignment: its representation strongly organizes \emph{what} an image depicts, while cues describing \emph{how well} it is perceived receive substantially less emphasis. Direct CLIP-based IQA therefore avoids domain-specific training, but quality-related variations remain less salient than semantic content in its representation~\cite{grmpiqa,libridging}.

This tension motivates our central hypothesis: perceptual quality is not absent from frozen CLIP, but is under-emphasized by its semantic-dominant geometry. Prior evidence that frozen visual encoders retain acquisition and processing traces and can recover distortion-sensitive cues supports this view~\cite{ramos2025processing,qualiclip}; what remains unclear is whether these cues exhibit any consistency across quality domains. To investigate this, inspired by the notion that human-interpretable concepts can be represented as directions in feature space~\cite{tcav}, we extract diagnostic quality directions independently from several heterogeneous IQA datasets using the difference between high- and low-quality feature centroids. These directions are not identical, but show clear non-random alignment, with most of their cross-dataset variation concentrated in a few principal components. We refer to this empirical regularity as a \emph{quality-relevant structure}, suggesting transferable quality-related components alongside domain-specific variation. This observation also gives synthetic data a different role: instead of imitating every target distribution, an accessible synthetic source can be used to expose a useful quality tendency already present in CLIP.

Motivated by this cross-domain alignment, we instantiate a deliberately simple and deployable quality prior from a single accessible source,  where quality ordering is derived from MOS when available, or from distorted–pristine similarity in its absence. We then amplify the components of both image and quality-text embeddings along this prior before applying the standard CLIP similarity readout. This source-derived intervention exploits the observed transferable tendency without explicitly estimating a multi-domain subspace. The entire procedure keeps CLIP frozen and requires neither target images nor optimization. Conceptually, it is consistent with comparison-based perceptual scaling and the selective gain of task-relevant visual responses~\cite{thurstone2017law,treue1999feature,martinez2004feature}: contrasting perceptual anchors exposes a weak quality dimension, and increasing its gain makes that dimension more discriminative.


Our main contributions can be summarized as follows:
\begin{itemize}
    \item We provide empirical evidence of non-random cross-domain alignment and low-dimensional organization among quality directions in frozen CLIP, revealing transferable quality-related regularities alongside domain-specific variation.
    \item We introduce a simple target-data-free and training-free framework that extracts a source-derived quality prior, from either MOS or pristine affinity, and amplifies quality-relevant components in image and text features.
    \item Extensive experiments demonstrate the effectiveness of the proposed method and its generalization across diverse held-out IQA domains.
\end{itemize}

\section{Related Work}
\label{sec:related_work}

\subsection{Cross-Domain and Synthetic-to-Real BIQA}

Modern BIQA methods employ content-adaptive regression, multi-scale modeling, ranking objectives, and spatial--channel attention to achieve strong performance on established benchmarks~\cite{HyperIQA,musiq,tres,yang2022maniqa}. Cross-domain BIQA moves beyond this matched-distribution setting and studies how quality knowledge learned from an accessible source can transfer to unseen domains.

Existing approaches mainly improve transfer in two ways. One broadens the training distribution or constructs cross-dataset ranking supervision from laboratory, synthetic, and in-the-wild images~\cite{unique,ofbiqa}. The other adapts a source predictor to unlabeled target samples through quality-aware style or frequency alignment, source-free adaptation, or test-time optimization~\cite{styleam,freqalign,SFUDA,tta}. These strategies reduce the need for target MOS, but still require task-specific training or target-dependent computation. More recent source-centric methods explicitly address the mismatch induced by synthetic distortions. DGQA~\cite{dgqa} and GDCIQA~\cite{gdciqa} model distortion or domain relevance and combine source selection with source--target alignment, whereas SynDR-IQA~\cite{syndriqa} reshapes the synthetic distribution by increasing content diversity and suppressing redundant distortion clusters. Despite their different mechanisms, these methods use synthetic data to train or adapt a dedicated BIQA predictor. PromptIQA~\cite{promptiqa} takes a different route to adaptation, conditioning a model trained on mixed labeled IQA datasets on image--score pairs that specify the target assessment criterion. Our method gives the source a more limited role: it is used once to extract a quality-oriented prior from frozen CLIP, which is then reused across targets without distribution matching or retraining.

\subsection{Vision-Language Models for Image Quality Assessment}

Vision--language pre-training provides an alternative route to transferable quality assessment. Lightweight methods read quality from frozen CLIP through antonym prompts or a magnitude-aware similarity, while learned variants model joint quality--scene--distortion correspondence or text-defined quality levels~\cite{clipiqa,maclip,LIQE,qalign}. Collectively, they establish language as an effective interface for perceptual scoring, ranging from direct embedding comparison to trained multimodal prediction. Quality-oriented adaptation further exploits ordered synthetic degradations~\cite{qualiclip}, transferable prompts~\cite{grmpiqa}, gradient regulation, and perceptual-manifold alignment to make vision--language representations more distortion-sensitive~\cite{libridging}. Together with evidence that frozen visual encoders retain acquisition and processing traces despite semantic pre-training~\cite{ramos2025processing}, these results support the presence of latent perceptual cues. However, they generally expose such cues through representation, prompt, or parameter learning; our focus is a closed-form intervention in the frozen feature space.

Another line strengthens perceptual evidence by changing the observation and reasoning process. DepictQA~\cite{you2024depicting} employs multimodal language modeling to generate descriptive and comparative quality judgments, enabling more interpretable assessments of visual distortions. Zoom-IQA~\cite{zoomiqa} learns to identify informative image regions and iteratively refine quality assessment, improving \emph{where} and \emph{how} perceptual evidence is acquired. These gains rely on task-specific optimization and multi-stage inference. Tool-IQA~\cite{tooliqa} is structurally different from both direct VLM scoring and learned visual reasoning: it formulates IQA as an agentic tool-use problem and trains an assessment agent to invoke magnification and gamma correction during iterative evaluation. Its strong performance therefore reflects a complete trained system with an adaptive tool-calling policy and repeated inference, rather than a single frozen representation. Our work studies a complementary lightweight setting: it generates no auxiliary image views and directly amplifies a source-derived quality direction in frozen image and text embeddings before the standard similarity readout.

\section{Method}
\label{sec:method}

\subsection{Problem Formulation and Overview}
\label{sec:method_overview}

Let $\mathcal{D}_s$ be an accessible source collection and let $\mathbb{P}_{T}$ denote an unknown distribution over possible target domains. For a frozen CLIP image--text encoder pair $(E_I,E_T)$, we formalize a source-derived predictor and its desired cross-domain utility as
\begin{equation}
\begin{aligned}
    \boldsymbol{\phi}_s
    &=\Phi(\mathcal{D}_s;E_I),\\
    s_{\boldsymbol{\phi}_s}(x)
    &=G\!\left(E_I(x),E_T(\mathcal{P}^{+},\mathcal{P}^{-});
      \boldsymbol{\phi}_s\right),
    \\
    \mathcal{J}(\boldsymbol{\phi}_s)
    &=\mathbb{E}_{\mathcal{D}_t\sim\mathbb{P}_{T}}
      \!\left[\rho_{\mathcal{D}_t}(s_{\boldsymbol{\phi}_s},y_t)\right],
\end{aligned}
    \label{eq:problem_formulation}
\end{equation}
where $\mathcal{P}^{+}$ and $\mathcal{P}^{-}$ are positive- and negative-quality prompts, $y_t$ denotes human quality scores used only for evaluation, and $\rho$ is a correlation criterion such as SRCC or PLCC. The desideratum is that $\mathcal{J}$ remain high across unseen domains. Crucially, neither $\mathbb{P}_{T}$ nor any realization $\mathcal{D}_t$ is available when constructing $\boldsymbol{\phi}_s$; the encoders are frozen and no target-dependent parameter selection is permitted. Eq.~\ref{eq:problem_formulation} therefore cannot be optimized directly. Throughout, $\operatorname{Norm}(\mathbf{z})=\mathbf{z}/\lVert\mathbf{z}\rVert_2$.

\begin{figure}[t]
    \centering
    \includegraphics[width=\linewidth]{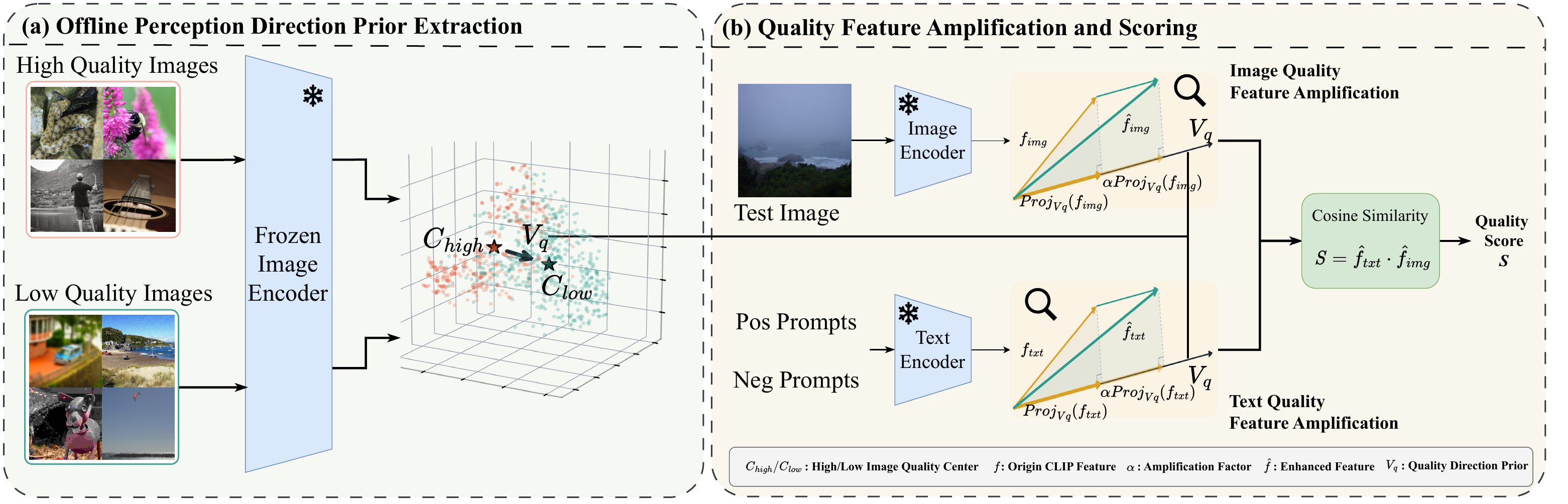}
    \caption{Method overview. (a) Relative high- and low-quality source anchors define $\mathbf{v}_q$ in frozen CLIP. (b) The test-image feature and Pos--Neg text contrast are enhanced according to the source quality orientation and compared by cosine similarity.}
    \label{fig:method_overview}
\end{figure}

To obtain a tractable source-only solution, we adopt a minimal working hypothesis: a frozen CLIP feature contains a quality-sensitive component that can be selectively reweighted. Let $\Pi_{\mathcal Q}$ denote orthogonal projection onto the unknown quality-relevant structure $\mathcal Q$. An ideal intervention would preserve the remaining representation while increasing the gain of $\Pi_{\mathcal Q}\mathbf{f}$ by a factor controlled by $\alpha\geq0$. Our approximation is motivated by two perceptual principles. Comparison-based scaling represents a latent perceptual attribute through relative judgments between contrasting conditions~\cite{thurstone2017law}; accordingly, relative high- and low-quality clusters serve as opposing anchors, and their centroid difference provides a source-identifiable direction of quality change. Selectively increasing this component is also consistent in spirit with feature-based attentional gain, which strengthens responses aligned with a task-relevant visual property~\cite{treue1999feature}. Because the complete $\mathcal Q$ cannot be identified without broader domain information, we retain only this contrastive direction $\mathbf{v}_q$ as a feasible approximation:
\begin{equation}
\begin{aligned}
    \widehat{\mathbf{f}}_{\mathrm{ideal}}
    &=\operatorname{Norm}\!\left[
      \mathbf{f}+\alpha\Pi_{\mathcal Q}\mathbf{f}
      \right]\\
    &\approx\operatorname{Norm}\!\left[
      \mathbf{f}+\alpha(\mathbf{f}^{\top}\mathbf{v}_q)\mathbf{v}_q
      \right]
    \equiv\mathcal{A}_{\alpha}(\mathbf{f};\mathbf{v}_q).
\end{aligned}
    \label{eq:amplification}
\end{equation}
These connections motivate the design rather than claim a mechanistic model of human vision. The approximation assumes only that the high--low contrast captures a useful quality-sensitive component. The resulting prior $\boldsymbol{\phi}_s=(\mathbf{c}_H,\mathbf{c}_L,\mathbf{v}_q)$ supplies both the direction used for image amplification and the ordered anchors used to calibrate the Pos--Neg text contrast. Their enhanced features are finally compared by cosine similarity, as summarized in Figure~\ref{fig:method_overview}. The entire approximation is constructed once and reused without target-specific changes.

\subsection{Source Perception Prior Extraction}
\label{sec:quality_direction}

Given relative high- and low-quality source sets $\mathcal{S}_H$ and $\mathcal{S}_L$, their centroids and ordered direction are written compactly as
\begin{equation}
    \mathbf{c}_{z}
    =\frac{1}{|\mathcal{S}_{z}|}
      \sum_{i\in\mathcal{S}_{z}}
      \operatorname{Norm}(E_I(x_i)),
    \quad z\in\{H,L\};
    \qquad
    \mathbf{v}_q=\operatorname{Norm}(\mathbf{c}_{H}-\mathbf{c}_{L}).
    \label{eq:quality_direction}
\end{equation}
When MOS is available, $\mathcal{S}_H$ and $\mathcal{S}_L$ are selected from the two ends of the score distribution. Our default KADIS~\cite{lin2019kadid} construction instead requires no MOS and uses only pristine--distortion pairs.

\begin{figure}[h]
    \centering
    \includegraphics[width=0.6\linewidth]{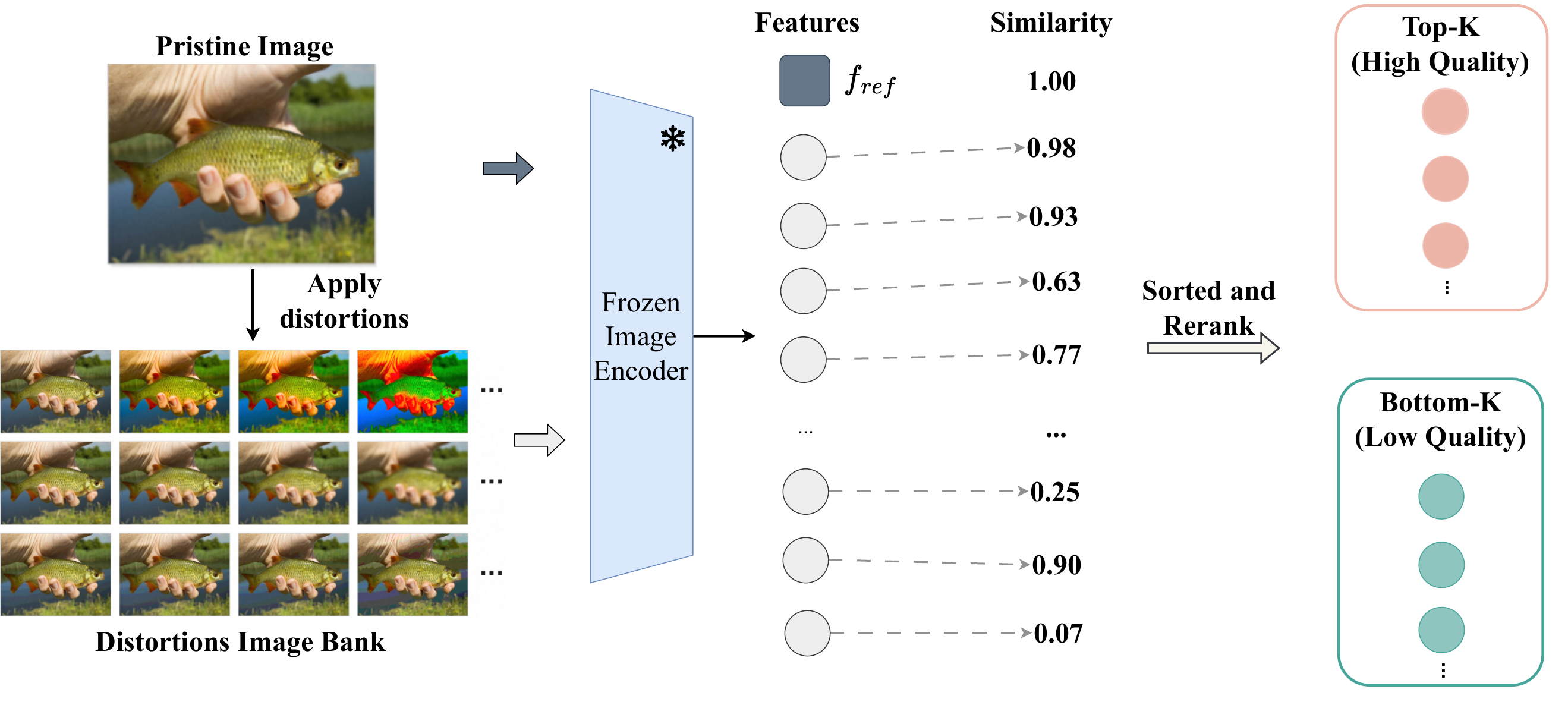}
    \caption{MOS-free anchor construction. Distortions are ranked by their frozen-CLIP affinity to the corresponding pristine image. The Top-$K$ variants plus the pristine feature and the Bottom-$K$ variants form the two anchor pools used to construct $\mathbf{v}_q$.}
    \label{fig:reference_affinity}
\end{figure}

For each pristine image $x_r^0$, we encode its $M=125$ distorted variants $\{x_r^j\}_{j=1}^{M}$ and rank them by pristine affinity $a_r^j=(\mathbf{f}_r^0)^{\top}\mathbf{f}_r^j$, where $\mathbf{f}_r^j=\operatorname{Norm}(E_I(x_r^j))$. Define $\mathcal{I}_{r,H}=\{0\}\cup\operatorname{TopK}_{1\leq j\leq M}(a_r^j)$ and $\mathcal{I}_{r,L}=\operatorname{BottomK}_{1\leq j\leq M}(a_r^j)$. The same expression gives both global centroids:
\begin{equation}
    \mathbf{c}_{z}
    =\frac{1}{R}\sum_{r=1}^{R}
      \frac{1}{|\mathcal{I}_{r,z}|}
      \sum_{j\in\mathcal{I}_{r,z}}\mathbf{f}_r^j,
    \qquad z\in\{H,L\}.
    \label{eq:reference_centroids}
\end{equation}
Within-reference ranking controls content variation, while aggregation across references and distortion types reduces content- and distortion-specific effects. The affinity identifies contrasting anchors rather than serving as a predicted MOS. Figure~\ref{fig:reference_affinity} illustrates the construction.

\subsection{Quality Feature Amplification and Scoring}
\label{sec:feature_amplification}

\paragraph{Image feature.}
For a test image $x$, let $\mathbf{f}_I=\operatorname{Norm}(E_I(x))$. We apply the source approximation in Eq.~\ref{eq:amplification} to obtain $\widehat{\mathbf{f}}_I=\mathcal{A}_{\alpha}(\mathbf{f}_I;\mathbf{v}_q)$. Before normalization, this update preserves the component orthogonal to $\mathbf{v}_q$ and scales its directional component by $1+\alpha$.

\paragraph{Anchor-guided text amplification.}
The source prior also provides visual anchors for calibrating the quality-text prototypes. Let $t_+$ and $t_-$ denote the normalized positive- and negative-quality text prototypes, and let $\bar{c}_H = \operatorname{Norm}(c_H)$ and $\bar{c}_L = \operatorname{Norm}(c_L)$. We form $T = [t_+; t_-]$ and $C = [\bar{c}_H; \bar{c}_L]$, and compute
\begin{equation}
P = \operatorname{Softmax}_{\mathrm{row}}(TC^\top / \tau_a), \qquad U = T + \lambda PC,
\end{equation}
\begin{equation}
\hat{T} = \operatorname{Norm}_{\mathrm{row}}(U), \qquad \hat{f}_T = \operatorname{Norm}(\hat{t}_+ - \hat{t}_-).
\end{equation}
Each text prototype incorporates a similarity-weighted combination of the source visual anchors. This introduces source-derived quality information into the text readout while retaining the original text prototype through the residual connection. We use $\lambda = \alpha$ throughout. The image and text branches share the same source quality direction prior but use different transformations. The image branch explicitly amplifies the projection along $v_q$, whereas the text branch calibrates the quality contrast using the two visual anchors. To make this connection explicit, let $u_+$ and $u_-$ be the rows of $U$, and let $p_H^+$ and $p_H^-$ be their respective weights on the high-quality anchor:
\begin{equation}
u_+ - u_- = (t_+ - t_-) + \lambda (p_H^+ - p_H^-)(\bar{c}_H - \bar{c}_L).
\end{equation}
Thus, the correction to the text contrast is induced by the high--low visual anchor direction. Both branches are constructed from the same source anchors and remain fixed across target domains. Interestingly, both have a base-plus-guidance-residual form, algebraically reminiscent of classifier-free guidance (CFG)~\cite{cfg}. Here the source quality contrast acts as the condition, the feature projection produces an input-dependent residual, and $\alpha$ controls its strength. This is a structural correspondence rather than an application of generative CFG: the condition is injected once into a frozen feature instead of combining conditional and unconditional predictions during iterative generation.

Because the Pos-Neg difference is already contained in $\widehat{\mathbf{f}}_T$, the final score is a single cosine similarity:
\begin{equation}
    s_{\boldsymbol{\phi}_s}(x)
    =\widehat{\mathbf{f}}_I^{\top}\widehat{\mathbf{f}}_T.
    \label{eq:quality_score}
\end{equation}
All source quantities and the text feature are precomputed. Inference requires one frozen image-encoder pass, one directional residual update, and one cosine similarity, with no target-domain adaptation data or learnable parameters.

\section{Experiments}
\label{sec:experiments}

\subsection{Experimental Setup}
\label{sec:exp_setup}

\paragraph{Datasets.}
We evaluate on several benchmarks covering conventional synthetic distortions (LIVE~\cite{live}, CSIQ~\cite{csiq}, TID2013~\cite{tid2013}, and KADID-10K~\cite{lin2019kadid}), algorithmic distortions (PIPAL~\cite{pipal}), authentic distortions (LIVEC~\cite{livec}, KonIQ-10K~\cite{koniq10k}, SPAQ~\cite{spaq}, BID~\cite{bid}, and FLIVE~\cite{flive}), and AIGC quality (AGIQA-1K~\cite{agiqa1k} and AGIQA-3K~\cite{li2023agiqa3k}). KADIS is used only as the accessible synthetic source bank for constructing the default direction. 


\paragraph{Implementation details and protocols.}
The default backbone is frozen CLIP RN50. We use the CLIP-IQA~\cite{clipiqa} and MA-CLIP~\cite{maclip} prompt ensemble, $R=100$ sampled KADIS references, Top-/Bottom-$K=50$ candidates per reference, and a fixed amplification factor $\alpha=2$. The pristine reference is added to the Top-$K$ candidates, yielding $K+1$ high-affinity and $K$ low-affinity anchors per reference. These choices are shared by all target datasets. Ours opinion-unaware uses pristine-distortion affinity from KADIS no MOS, whereas Ours with mos uses MOS-defined KADID source anchors to quantify the benefit of source supervision with $K=2000$. The KADIS construction is repeated over 15 independently sampled source sets, and the main tables report the median result. Extended implementation settings are reported in Appendix~\ref{sec:app_reproducibility}.

\subsection{Cross-Domain Generalization Performance}
\label{sec:main_results}

\subsubsection{Synthetic-to-Authentic Transfer}

Table~\ref{tab:kadid_to_authentic} reveals a favorable trade-off between predictive accuracy and methodological complexity. With a frozen CLIP backbone and no target access or optimization, Ours-KADID reaches an average SRCC/PLCC of 0.778/0.817, outperforming the traditional and source-trained VLM baselines and remaining competitive with dedicated cross-domain and reasoning-based systems. In particular, its large margin over CLIP-IQA+, which learns quality prompts from the same synthetic source, shows that directly reweighting the latent quality component transfers more effectively under this protocol than fitting the prompt alone. Tool-IQA obtains the highest average, but uses a trained agentic pipeline with multi-stage inference and is therefore best viewed as a system-level upper reference rather than a matched training-free comparison. PreSTA-S reaches 0.784/0.795 by using target features and labels to select a target-matched source subset~\cite{PreSTA}. Its unusually strong BID result likely benefits from source--target compatibility: BID is dominated by authentic blur, for which KADID contains closely related synthetic degradations. In contrast, both of our variants remain balanced across all three targets under one unchanged inference rule. Moreover, Ours-KADIS achieves 0.774/0.815 without source MOS, only 0.004/0.002 below the MOS-guided variant, showing that pristine affinity provides a nearly equally effective source prior. Measured inference overhead, offline construction time, and prior storage are reported in Appendix~\ref{sec:app_efficiency}.

\begin{table}[t]
    \centering
    \caption{Cross-domain IQA performance on authentic datasets. The best results within each method family are bolded and the top two of cross-domain family are in \textbf{bold} and \underline{underline}, respectively.}
    \label{tab:kadid_to_authentic}
    \scriptsize
    \setlength{\tabcolsep}{2.8pt}
    \resizebox{\linewidth}{!}{%
    \begin{tabular}{llcccccc}
        \toprule
        Method & Source & Train & Target & LIVEC & KonIQ-10K & BID & Average \\
        \midrule
        \multicolumn{8}{l}{\textit{Traditional IQA}} \\
        RankIQA~\cite{liu2017rankiqa}  & KADID & Yes & No & .491/.495 & .603/.551 & .510/.367 & .535/.471 \\
        DBCNN    & KADID & Yes & No & \textbf{.572/.589} & \textbf{.639/.618} & \textbf{.620/.609} & \textbf{.613/.606} \\
        HyperIQA& KADID & Yes & No & .490/.487 & .545/.556 & .379/.282 & .472/.442 \\
        MUSIQ    & KADID & Yes & No & .517/.524 & .554/.573 & .575/.600 & .549/.566 \\
        \midrule
        \multicolumn{8}{l}{\textit{VLM-based IQA}} \\
        CLIP-IQA+ & KADID & Yes & No & .512/.543 & .511/.515 & .474/.442 & .499/.500 \\
        LIQE      & KADID & Yes & No & .719/.726 & \textbf{.684}/.652 & .677/.680 & .693/.686 \\
        Q-Align   & KADID & Yes & No & .554/.643 & .573/.612 & .576/.651 & .568/.635 \\
        DeQA-score~\cite{deqa} & KADID & Yes & No & \textbf{.743/.795} & .677/\textbf{.703} & \textbf{.702/.743} & \textbf{.707/.747} \\
        \midrule
         \multicolumn{8}{l}{\textit{Reasoning- and agent-based IQA}} \\
        Qwen2.5-VL-7B      & KADID & Yes & No & .733/.760 & .754/.810 & .711/.725 &  .733/.765\\
        Qwen3-VL-8B-Ins~\cite{bai2025qwen3} & KADID & Yes & No & .779/.725 & .760/.772  &.729/.769 & .756/.755\\
        Q-Insight~\cite{qinsight}      & KADID & Yes & No & .761/.795 & .806/.829 & .784/.796 & .784/.807 \\
        VisualQuality-R1 & KADID & Yes & No & .792/.799 & .788/.811 & .788/.807 & .789/.806 \\
        Tool-IQA(Qwen3-8B)       & KADID & Yes & No & \textbf{.833/.854} & \textbf{.825/.848} & \textbf{.828/.842} & \textbf{.829/.848} \\
        \midrule
        \multicolumn{8}{l}{\textit{UDA cross-domain IQA}} \\
        StyleAM   & KADID & Yes & Yes & .584/.561 & .700/.673 & .637/.567 & .640/.600 \\
        FreqAlign & KADID & Yes & Yes & .618/.588 & .748/.721 & .674/.708 & .680/.673 \\
        DGQA      & KADID & Yes & Yes & .696/.690 & .681/.687 & .770/.753 & .716/.710 \\
        SynDR-IQA & KADID & Yes & No  & .713/.714 & .727/.735 & .788/.764 & .743/.737 \\
        GDCIQA          & KADID & Yes & Yes & .753/.756 & .721/.738 & .787/.781 & .754/.758 \\
        PreSTA-S~\cite{PreSTA}  & KADID & Yes & Yes & .744/.756 & .774/.782 & \textbf{.833/.846} & \textbf{.784/}.795 \\
        \midrule
        \textbf{Ours-KADIS(no MOS)} & KADIS  & \textbf{No} & \textbf{No} & \underline{.777/.813} & \underline{.757/.809} & \underline{.787/.824} & .774/\underline{.815} \\
        \textbf{Ours-KADID(MOS)} & KADID & \textbf{No} & \textbf{No} & \textbf{.781/.815} & \textbf{.775/.823} & .777/.812 & \underline{.778}/\textbf{.817} \\
        \bottomrule
    \end{tabular}}
\end{table}

\subsubsection{Target-Free Multi-Domain Evaluation}

Table~\ref{tab:trainfree_diverse} compares quality prediction across diverse domains, with separately labeled trained methods as contextual references.
In part (a) our prior improves over every zero-shot and CLIP-based training-free baseline on all six benchmarks, exceeding the baseline methods like MA-CLIP. The largest margins appear where distortions are synthetic and graded, as expected for a direction estimated from controlled degradations, yet the gains persist on authentic data, where such degradations never occur, indicating that the amplified component is not bound to the source distortion family. 

Part~(b) further evaluates held-out restoration and AIGC quality domains. Despite their substantial distribution shifts from the synthetic source, our method achieves the best training-free SRCC on all three datasets, with a particularly clear gain of $.078$ over MA-CLIP on AGIQA-1K. These consistent improvements demonstrate that the source-derived quality direction remains effective beyond conventional synthetic and authentic distortions. To provide a broader perspective, we include additional noteworthy observations and exploratory extensions in Appendix~\ref{sec:app_extensions}.

\begin{table*}[t]
    \centering
    \caption{Comparison of training-free IQA across diverse quality domains. Best results among training-free methods are in \textbf{bold}.}
    \label{tab:trainfree_diverse}
    \scriptsize
    \setlength{\tabcolsep}{2.7pt}
    \begin{minipage}[t]{0.560\linewidth}
        \centering
        \subcaption{Conventional synthetic and authentic benchmarks}
        \label{tab:trainfree_conv}
        \resizebox{\linewidth}{!}{%
        \begin{tabular}{lcccccc}
            \toprule
            Method & LIVEC & CSIQ & TID2013 & KADID & KonIQ & SPAQ \\
            \midrule
            \multicolumn{7}{l}{\textit{Zero-shot IQA}} \\
            NIQE~\cite{niqe}       & .450/.494 & .619/.690 & .311/.379 & .378/.388 & .530/.484 & .311/.264 \\
            QAC~\cite{QAC}  & .226/.284 & .480/.593 & .372/.419 &.239/.309 & .340/.291 & .440/.450 \\
            PIQE~\cite{piqe}       & .233/.314 & .512/.628 & .364/.462 & .237/.289 & .245/.206 & .232/.249 \\
            NPQI~\cite{npqi}      & .475/.492 & .634/.648 & .280/.400 & .391/.340 & .613/.614 & .600/.616 \\
            MDFS~\cite{mdfs}       & .482/.536 & .777/.791 & .536/.624 & .598/.594 & .733/.712 & .741/.718 \\
            \midrule
            \multicolumn{7}{l}{\textit{CLIP-based training-free IQA}} \\
            MA-CLIP~\cite{maclip}    & .743/.768 & .737/.783 & .599/.676 & .525/.549 & .755/.803 & .773/.778 \\
            CLIP-IQA    & .718/.749 & .698/.767 & .558/.652 & .474/.503 & .645/.721 & .772/.779 \\
            \midrule
            Ours-KADIS  & .777/.813 & .787/.837 & \textbf{.661/.719} & \textbf{.674/.681} & .757/.809 & .819/.825 \\
            \quad$\Delta$ & \up{.059}/\up{.064} & \up{.089}/\up{.070} & \up{.103}/\up{.067}
                        & \up{.200}/\up{.178} & \up{.112}/\up{.088} & \up{.047}/\up{.046} \\
            Ours-KADID  & \textbf{.781/.815} & \textbf{.796/.841} & .651/.712 & -- & \textbf{.775/.823} & \textbf{.822/.828} \\
            \quad$\Delta$
                        & \up{.063}/\up{.066} & \up{.098}/\up{.074} & \up{.093}/\up{.060}
                        & -- & \up{.130}/\up{.102} & \up{.050}/\up{.049} \\
            \bottomrule
        \end{tabular}}
    \end{minipage}%
    \hfill
    \begin{minipage}[t]{0.430\linewidth}
        \centering
        \subcaption{Held-out restoration and AIGC quality}
        \label{tab:trainfree_heldout}
        \resizebox{\linewidth}{!}{%
        \begin{tabular}{llccc}
            \toprule
            Method & IQA prior & PIPAL & AGIQA-1K & AGIQA-3K \\
            \midrule
            \multicolumn{5}{l}{\textit{Opinion-unaware training iqa}} \\
            Re-IQA~\cite{reiqa}      & Target & .568/.587 & .783/.840 & .811/.874 \\
            ARNIQA~\cite{agnolucci2024arniqa}     & KADIS & .634/.666 & .768/.849 & .803/.881 \\
            QualiCLIP~\cite{qualiclip}   & KADIS & .410/.424 & .736/.805 & .667/.735 \\
            GRepQ~\cite{grepq}       & FLIVE & .554/.568 & .740/.797 & .807/.858 \\
            CL-MI~\cite{clmi}     & KADIS  & .281/.282 & .474/.621 & .591/.665 \\
            \midrule
            \multicolumn{5}{l}{\textit{CLIP-based training-free IQA}} \\
            MA-CLIP~\cite{maclip}    & None  & .371/.393 & .528/.668 & .696/.734 \\
             CLIP-IQA    & None  & .369/.374 & .522/.663 & .652/.715 \\
            \midrule
            Ours-KADIS  & KADIS & .386/.408 & .606/.721 & \textbf{.724/.763} \\
            \multicolumn{2}{l}{\quad$\Delta$}
                        & \up{.017}/\up{.034} & \up{.084}/\up{.058} & \up{.072}/\up{.048} \\
            Ours-KADID  & KADID & \textbf{.402/.419} & \textbf{.619/.725} & .711/.756 \\
            \multicolumn{2}{l}{\quad$\Delta$ }
                         & \up{.033}/\up{.045} & \up{.097}/\up{.062} & \up{.059}/\up{.041} \\
            \bottomrule
        \end{tabular}}
    \end{minipage}
\end{table*}

\subsection{Cross-Dataset Geometry of Quality Directions}
\label{sec:shared_subspace_exp}

\begin{figure}[t]
    \centering

    \begin{subfigure}[t]{0.53\linewidth}
        \vspace{0pt}
        \centering
        \includegraphics[width=\linewidth]
        {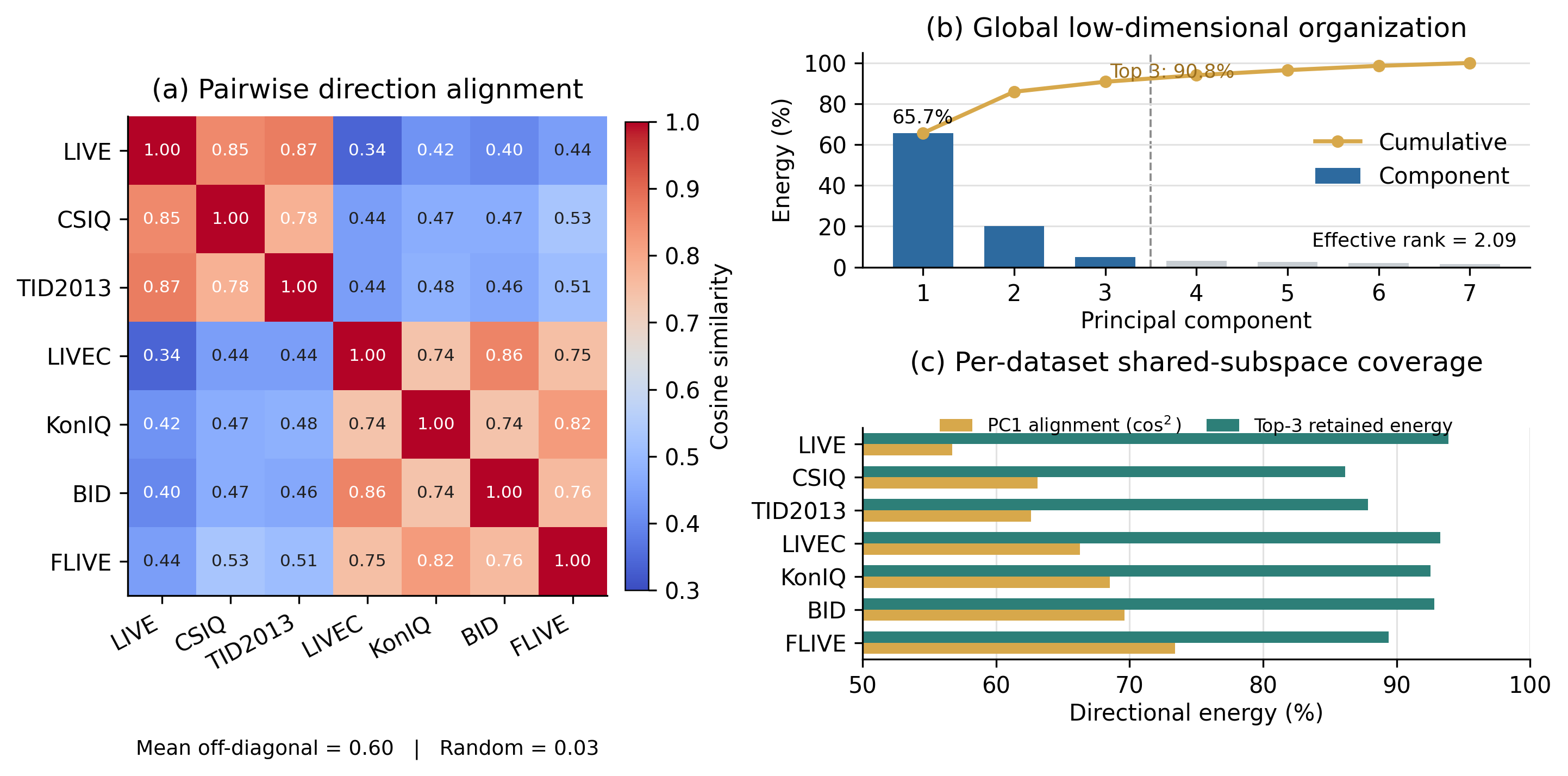}
        \caption{}
        \label{fig:shared_direction_geometry}
    \end{subfigure}
    \hfill
    \begin{subfigure}[t]{0.44\linewidth}
        \vspace{0pt}
        \centering
        \includegraphics[width=\linewidth]
        {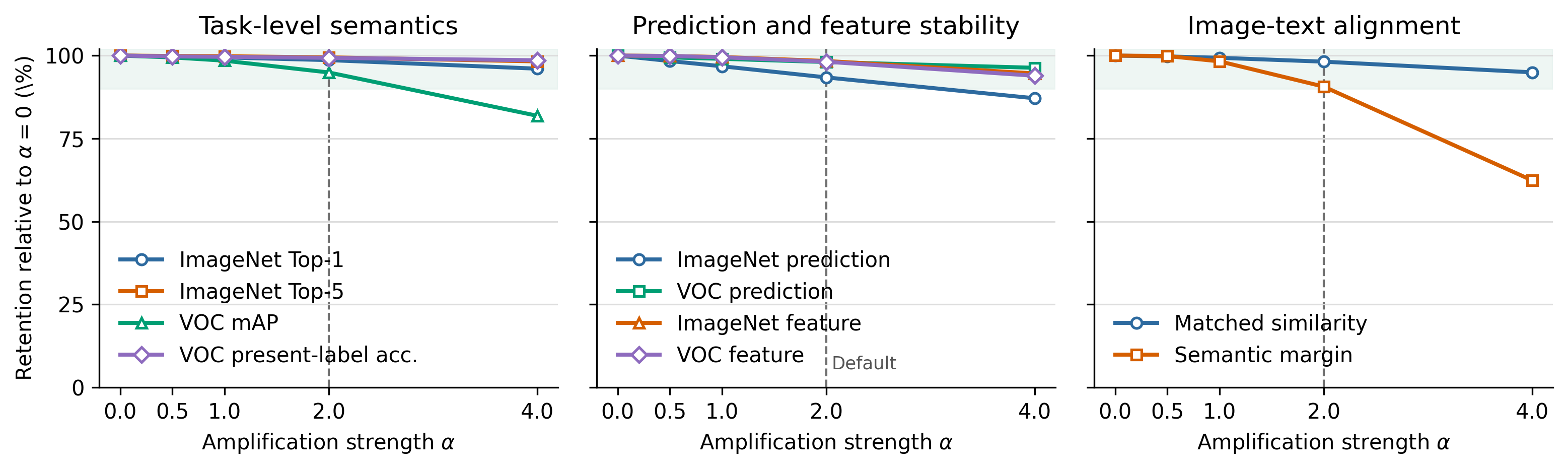}

        \vspace{3pt}

        \includegraphics[width=\linewidth]
        {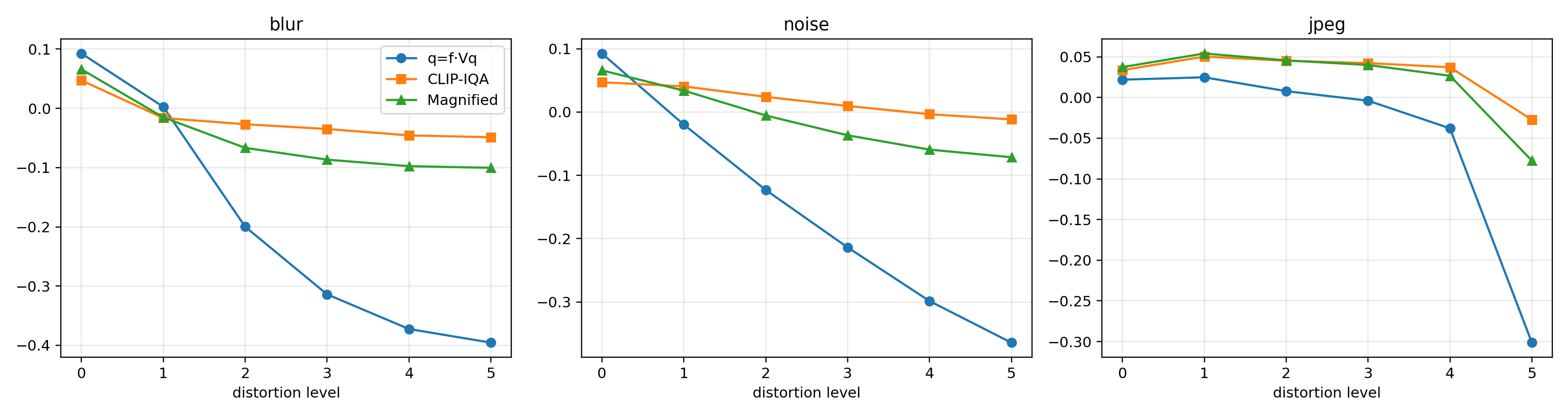}
        \caption{}
        \label{fig:amplification_analysis}
    \end{subfigure}

    \caption{
    Representation geometry and amplification behavior.
    (a) Independently constructed quality directions exhibit non-random
    alignment, low-dimensional organization, and distinct synthetic/authentic
    variations.
    (b) Amplification strengthens the response to increasing distortion (bottom) while
    largely retaining CLIP's semantic capability (top) within the useful range of
    $\alpha$.
    }
    \label{fig:geometry_and_amplification}
\end{figure}

We examine whether independently constructed quality directions share a common cross-dataset structure. For each dataset, we compute a high-minus-low MOS direction solely for diagnostic analysis; none of these target-derived directions is used for prediction. Figure~\ref{fig:shared_direction_geometry}(a) shows a mean off-diagonal cosine similarity of $0.60$, compared with approximately $0.03$ for random directions, providing clear evidence of a shared component. Meanwhile, the synthetic/authentic block structure and weaker cross-group alignment show that this component is not one identical universal axis. To characterize its dimensionality, we stack all dataset directions into a matrix and apply uncentered SVD. Here, the first principal component (PC1) denotes its leading right-singular vector, namely the axis capturing the largest shared directional energy. As shown in Panel~(b), PC1 accounts for $65.7\%$ of the total energy, while the first three components jointly account for $90.8\%$, yielding an effective rank of $2.09$. Panel~(c) further shows that projecting each direction onto this shared three-component basis retains $86.1\%$--$93.9\%$ of its energy, whereas their different alignments with PC1 preserve domain-specific variation. Together, these results reveal a low-dimensional quality-comparable organization containing both shared and domain-dependent components. The proposed KADIS direction is therefore not an estimate of the complete subspace, but a deployable single-source approximation aligned with its transferable component. The corresponding per-dataset PC1 alignments and energy-retention values are reported in Appendix~\ref{sec:app_representation}.

\paragraph{Leave-One-Dataset-Out Validation.}
To further examine whether the shared low-dimensional
structure generalizes beyond in-sample SVD, we conduct
a leave-one-dataset-out (LODO) analysis across seven
IQA datasets. For each dataset, we construct a normalized
quality direction from the highest- and lowest-MOS 20\%
of images. In each run, we estimate the shared subspace
using uncentered SVD of the other six directions and
evaluate the excluded direction without including it
in subspace estimation.

\begin{table}[t]
\centering
\caption{\textbf{LODO validation of the shared quality
structure.} PC1 Cos. denotes signed alignment with
the leading component estimated from the remaining
six datasets; PC1 and Top-3 Energy measure the
squared projection energy retained by the corresponding
subspace.}
\label{tab:lodo_geometry}
\small
\setlength{\tabcolsep}{7pt}
\begin{tabular}{lccc}
\toprule
\textbf{Held-out} &
\textbf{PC1 Cos.} &
\textbf{PC1 Energy} &
\textbf{Top-3 Energy} \\
\midrule
LIVE    & 0.6210 & 38.56\% & 82.28\% \\
CSIQ    & 0.6711 & 45.03\% & 73.75\% \\
TID2013 & 0.6920 & 47.88\% & 73.56\% \\
LIVEC   & 0.7305 & 53.36\% & 81.02\% \\
KonIQ   & 0.7266 & 52.79\% & 70.71\% \\
BID     & 0.7470 & 55.80\% & 80.60\% \\
FLIVE   & 0.6897 & 47.57\% & 64.59\% \\
\midrule
\textbf{Mean} &
\textbf{0.6968} &
\textbf{48.71\%} &
\textbf{75.22\%} \\
\bottomrule
\end{tabular}
\end{table}

As shown in Table~\ref{tab:lodo_geometry}, all seven
held-out directions exhibit positive alignment with
the leading component (mean cosine: 0.6968), while
the top three components retain 75.22\% of their
directional energy on average. We further perform
200 image-level bootstrap repetitions, reconstructing
the quality directions and subspace in each repetition.
The mean held-out PC1 cosine achieves a 95\%
confidence interval of [0.6737, 0.7011].
Additionally, 200 within-dataset MOS-label permutations
yield only 5.07\% mean Top-3 energy
($p \approx 0.005$), substantially below the observed
75.22\%. These results provide independent and
statistically supported evidence that the shared
quality structure generalizes beyond the datasets
used for subspace estimation. All target-derived
directions are used solely for diagnostic analysis
and never participate in our proposed method.

\subsection{Effect of Quality-Signal Amplification}
\label{sec:mechanism_exp}

\paragraph{Semantic retention.}
Because the intervention modifies a semantic representation, increased quality sensitivity is useful only if CLIP's original capabilities are largely retained. The upper plots of Figure~\ref{fig:amplification_analysis} evaluate this trade-off over the complete amplification sweep. At the shared default $\alpha=2$, 93.4\% of Top-1 predictions are unchanged and the enhanced features retain a cosine similarity of 0.984 to their original counterparts on ImageNet~\cite{deng2009imagenet}. On VOC2007~\cite{voc2007}, mAP retains $94.9\%$ of its baseline value, present-label accuracy changes only from 0.871 to 0.866. Matched image-text similarity also retains 98.2\% of its original value. Thus, the default update substantially increases quality-directional energy while preserving most task-level recognition, feature geometry, and cross-modal alignment. The result supports semantic retention, rather than exact semantic invariance.

\begin{wrapfigure}{r}{0.44\columnwidth}   
    \centering
    \vspace{-\intextsep}                  
    \includegraphics[width=\linewidth]{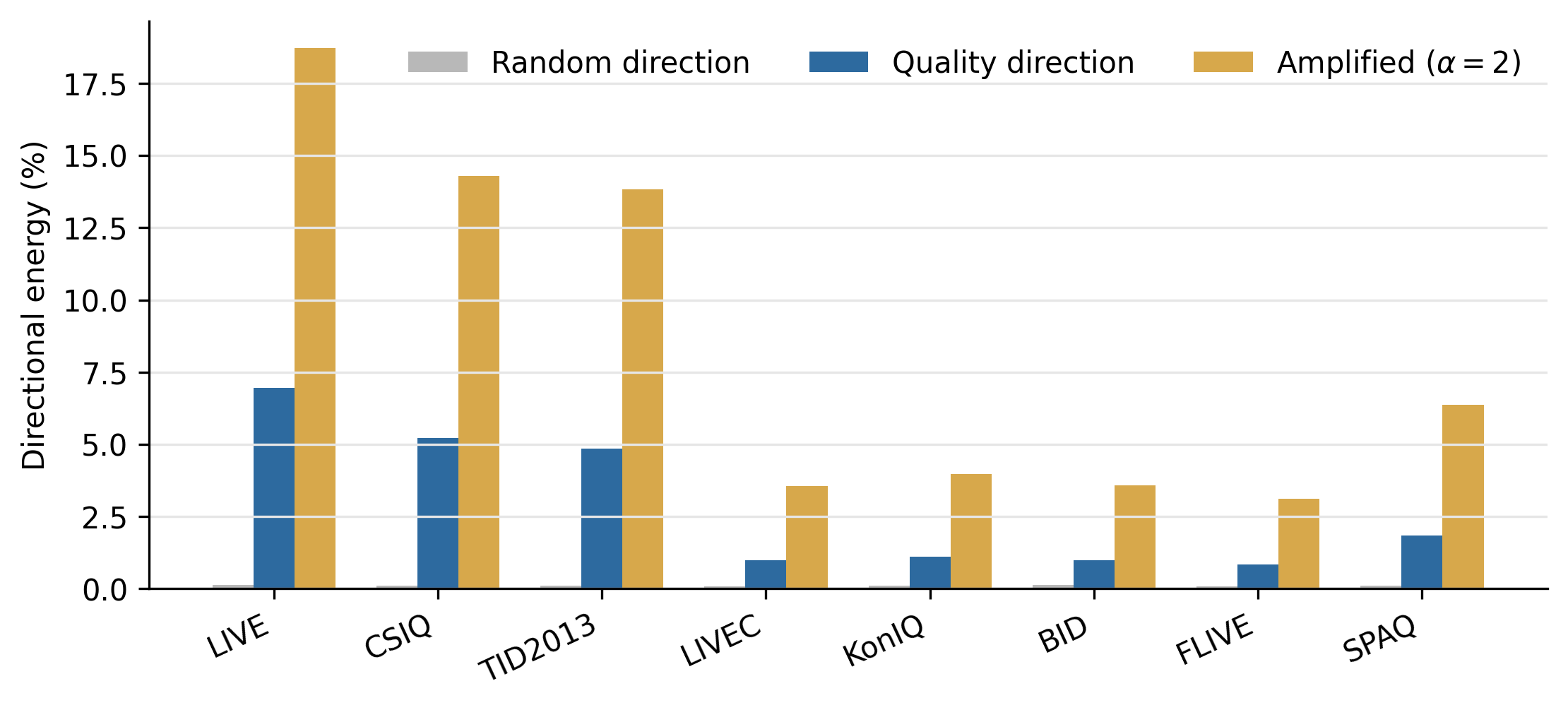}
    \captionsetup{font=small}
    \caption{Feature energy along the source-derived quality direction, compared
             with a random one-dimensional direction; amplification selectively
             increases the contribution of the quality direction.}
    \label{fig:directional_energy}
    \vspace{-\intextsep}
\end{wrapfigure}

\paragraph{Directional energy and quality sensitivity.}
For a unit feature $\mathbf{f}$ and unit direction $\mathbf{v}_q$, we measure the one-dimensional directional energy $\rho(\mathbf{f})=\lVert(\mathbf{f}^{\top}\mathbf{v}_q)\mathbf{v}_q\rVert_2^2$. As shown in Figure~\ref{fig:directional_energy}, the KADIS direction occupies $2.85\%$ of the normalized feature energy on average across eight representative datasets. Although small relative to the complete representation, this one-dimensional projection contains $26.2\times$ the energy of a random one-dimensional direction ($0.108\%$). The proposed update raises the average directional contribution to $8.43\%$ at $\alpha=2$, directly confirming that it selectively increases the gain of a structured but underweighted component.

Energy alone does not establish that this component responds to perceptual degradation. We therefore apply progressively stronger blur, noise, and JPEG compression to the same pristine images and track three quantities in the lower plots of Figure~\ref{fig:amplification_analysis}. The projection changes strongly as blur and noise increase and shows a pronounced response to severe JPEG compression, whereas the original CLIP-IQA score varies over a much narrower range. 
Amplification transfers this directional sensitivity into the quality readout, yielding a larger response range across each distortion series while still retaining the original CLIP feature. These controlled trajectories directly connect the geometric operation to increased distortion sensitivity. For more detailed experimental analyses and results, please refer to Appendix~\ref{sec:app_representation} and Appendix~\ref{sec:app_semantics}.




\subsection{Ablation of the Proposed Design}
\label{sec:ablations}

\paragraph{Image and text contributions.}
Table~\ref{tab:component_ablation} separates the two branches. Direct image-feature amplification accounts for most of the gain, while calibrating the text contrast with the same ordered source anchors provides a smaller but consistent complement. Their combination performs best or ties for best across the four authentic datasets, supporting complementary branch-specific updates under shared source-derived quality guidance. Additional analyses are provided in Appendices~\ref{sec:app_ablations} and~\ref{sec:app_qualitative}.

\begin{table*}[t]
    \centering
    \begin{minipage}[t]{0.340\linewidth}
        \centering
        \caption{Component ablation using the KADIS direction with $\alpha=2$.}
        \label{tab:component_ablation}
        \scriptsize
        \setlength{\tabcolsep}{3pt}
        \resizebox{\linewidth}{!}{%
        \begin{tabular}{lcccc}
            \toprule
            Variant & LIVEC & KonIQ & BID & SPAQ \\
            \midrule
            Frozen CLIP  & .718/.749 & .645/.721 & .757/.787 & .772/.779 \\
            Text only    & .732/.763 & .668/.742 & .766/.796 & .783/.784 \\
            Image only   & .774/.809 & .751/.805 & .787/.822 & .813/.819 \\
            Image + text & \textbf{.777/.813} & \textbf{.757/.809}
                         & \textbf{.787/.824} & \textbf{.819/.825} \\
            \bottomrule
        \end{tabular}}
    \end{minipage}\hfill
    \begin{minipage}[t]{0.310\linewidth}
        \centering
        \caption{Quality-direction construction. Average transfer over 4 datasets.}
        \label{tab:direction_construction}
        \scriptsize
        \setlength{\tabcolsep}{3pt}
        \resizebox{\linewidth}{!}{%
        \begin{tabular}{lcc}
            \toprule
            Construction & Avg. SRCC & Avg. PLCC \\
            \midrule
            CLIP pseudo-score split & .733 & .764 \\
            Distortion-level split  & .766 & .791 \\
            SVD subspace            & .767 & .793 \\
            Pristine affinity       & \textbf{.772} & \textbf{.797} \\
            \bottomrule
        \end{tabular}}
    \end{minipage}\hfill
    \begin{minipage}[t]{0.325\linewidth}
        \centering
        \caption{Retrospective validation of the ranking surrogate on KADID-10k. }
        \label{tab:ranking_surrogate}
        \scriptsize
        \setlength{\tabcolsep}{3pt}
        \resizebox{\linewidth}{!}{%
        \begin{tabular}{lcc}
            \toprule
            Diagnostic & Dist.\ level & Prist.\ affinity \\
            \midrule
            Within-ref.\ SRCC      & $.6851\!\pm\!.028$ & $\mathbf{.7839\!\pm\!.039}$ \\
            Cross-type PairAcc     & $79.20\%$ & $\mathbf{85.86\%}$ \\
            High--low anchor gap   & $1.5429$  & $\mathbf{1.7135}$ \\
            Five-bin MOS $R^2$     & $.4543$   & $\mathbf{.5750}$ \\
            \bottomrule
        \end{tabular}}
    \end{minipage}
\end{table*}
\paragraph{Quality-prior construction.}
Table~\ref{tab:direction_construction} compares alternative direction estimators using the complete readout, averaged over LIVE, KADID-10K, LIVEC, and KonIQ-10K. Although several constructions are effective, pristine-affinity anchors achieve the best average transfer and slightly outperform the more elaborate SVD alternative. Table~\ref{tab:ranking_surrogate} provides a retrospective explanation: on the held-out MOS-labeled KADID-10K, pristine affinity agrees more closely with human quality than nominal distortion levels across all four diagnostics. It therefore provides a more reliable cross-distortion surrogate for constructing the quality direction without MOS. Additional experiments regarding quality-aware direction construction are provided in Appendix~\ref{sec:app_affinity}.

\section{Conclusion}
\label{sec:conclusion}

We reveal a partially shared quality-comparable structure across heterogeneous IQA domains in frozen CLIP and approximate it with a simple source-derived direction. By amplifying the corresponding components of both image and text features, our method consistently improves quality prediction across diverse target domains without target data, parameter updates, or additional modules, while largely retaining semantic discrimination. These results show that synthetic data need not imitate every target distribution; it can instead expose transferable perceptual priors already encoded in frozen latent representations. This simple yet effective perspective offers a practical foundation for training-free cross-domain IQA and future multidimensional quality guidance. Representative failure cases and a discussion of limitations are provided in Appendix~\ref{sec:app_limitations}.

\newpage
\subsection*{AI use statement}


In this work, we utilized LLMs to assist in improving the grammar, clarity, and overall readability of this manuscript. All scientific claims, experimental results, and core ideas were conceived and articulated by the human authors. We take responsibility for the final content of this work, including text, claims, or artifacts produced with the aid of generative AI.

\subsection*{Reproducibility statement}

We have provided implementation details in Sec. ~\ref{sec:exp_setup} and more experimental setups and data source details can be found in the Appendix~\ref{sec:app_reproducibility}. The core code can also be found in the \textbf{Supplementary Materials}.


\bibliography{iclr2027_conference}
\bibliographystyle{iclr2027_conference}

\newpage
\appendix
\section{Extended Ablation and Robustness Analysis}
\label{sec:app_ablations}

\subsection{Transfer across Frozen Backbones}

Table~\ref{tab:backbone_ablation} applies the same quality-guidance framework to different frozen encoders. The gains are observed not only on RN50 but also on CLIP ViT-B/32, CLIP ViT-L/14, SigLIP~\cite{siglip}, and a Qwen2.5-VL~\cite{qwen2.5vl} feature readout. The absolute performance varies because these encoders organize image and text features differently, but the consistent direction of improvement suggests that the intervention is not tied to one RN50 implementation. 

\begin{table}[h]
    \centering
    \caption{Backbone ablation. Each entry is SRCC/PLCC.}
    \label{tab:backbone_ablation}
    \small
    \begin{tabular}{lccc}
        \toprule
        Backbone & LIVEC & KonIQ & BID \\
        \midrule
        CLIP RN50 & .718/.749 & .645/.721 & .757/.787 \\
        \quad + Ours & \textbf{.777/.813} & \textbf{.757/.809} & \textbf{.787/.824} \\
        CLIP ViT-B/32 & .640/.647 & .568/.622 & .658/.664 \\
        \quad + Ours & \textbf{.697/.702} & \textbf{.622/.675} & \textbf{.680/.710} \\
        CLIP ViT-L/14 & .546/.543 & .523/.549 & .557/.547 \\
        \quad + Ours & \textbf{.611/.609} & \textbf{.567/.611} & \textbf{.606/.609} \\
        SigLIP & .535/.579 & .443/.482 & .423/.475 \\
        \quad + Ours & \textbf{.611/.640} & \textbf{.565/.602} & \textbf{.519/.551} \\
        Qwen2.5-VL feature readout & .302/.288 & .197/.211 & .271/.274 \\
        \quad + Ours & \textbf{.309/.294} & \textbf{.216/.232} & \textbf{.284/.288} \\
        \bottomrule
    \end{tabular}
\end{table}

\subsection{Natural--Pure-Distortion Anchor Control}

We further test whether an explicit quality-ranked distortion bank is necessary, or whether an extreme naturalness contrast is already sufficient. The control uses unmodified natural images as the high-quality cluster and content-free noise images as the low-quality cluster. We generate noise at eight spatial block scales from 1 to 128 pixels and report the best scale for each target, giving this control a target-wise oracle advantage. As shown in Table~\ref{tab:pure_distortion_anchors}, the natural--noise direction improves the matched CLIP-IQA baseline on all four datasets, increasing the average SRCC/PLCC from $.651/.684$ to $.721/.754$. Thus, even low-quality anchors without scene content or human quality labels can expose a generic naturalness--degradation tendency in CLIP space.

This coarse contrast is nevertheless not equivalent to the proposed quality prior. At a representative 32-pixel noise scale, its direction has a moderate cosine alignment of $.61$--$.64$ with the paired direction across the four evaluation settings, indicating a shared component rather than an arbitrary axis. However, its preferred noise scale varies across targets, and it remains below the paired construction on every target despite target-wise scale selection, with an average gap of $.050$ SRCC and $.041$ PLCC. This pattern is consistent with pure noise capturing a broad corruption cue, while content-preserving high/low-quality comparisons better suppress scene variation and represent more diverse quality changes. The experiment therefore supports both the simplicity of contrastive direction construction and the transfer advantage of quality-structured natural-image anchors.

\begin{table}[h]
    \centering
    \caption{Ablation of pure-distortion low-quality anchors under a matched diagnostic protocol.}
    \label{tab:pure_distortion_anchors}
    \small
    \begin{tabular}{lccccc}
        \toprule
        Anchor construction & KonIQ & LIVEC & LIVE & KADID & Average \\
        \midrule
        CLIP-IQA & .643/.718 & .718/.749 & .770/.767 & .474/.504 & .651/.684 \\
        Natural--noise (oracle scale) & .698/.769 & .731/.773 & .866/.864 & .589/.609 & .721/.754 \\
        Paired high/low quality (ours) & \textbf{.754/.806} & \textbf{.777/.813} & \textbf{.877/.881} & \textbf{.674/.681} & \textbf{.771/.795} \\
        \bottomrule
    \end{tabular}
\end{table}

\subsection{Feature-Fusion Operators}

Table~\ref{tab:fusion_ablation} compares the proposed residual update with using the directional projection alone and with two direct feature-fusion baselines. The projection alone discards most of CLIP's complementary representation and performs poorly. Concatenation and averaging retain more information, but the base-plus-directional-residual update is the most consistent across datasets. This supports amplifying the quality component while retaining the original feature rather than replacing it.

\begin{table}[h]
    \centering
    \caption{Feature-fusion ablation. Each entry is SRCC/PLCC.}
    \label{tab:fusion_ablation}
    \small
    \begin{tabular}{lcccc}
        \toprule
        Fusion & LIVEC & KonIQ & KADID & LIVE \\
        \midrule
        Projection only & .469/.511 & .499/.536 & .465/.537 & .298/.420 \\
        Concatenation & .770/.805 & .740/.801 & .646/.656 & .873/.871 \\
        Mean fusion & .768/.792 & .740/.800 & .645/.655 & .871/.869 \\
        Residual amplification & \textbf{.777/.813} & \textbf{.757/.809} & \textbf{.674/.681} & \textbf{.881/.884} \\
        \bottomrule
    \end{tabular}
\end{table}


\subsection{Direction Perturbation Controls}

To distinguish quality guidance from an arbitrary one-direction feature perturbation, we replace $\mathbf{v}_q$ with a random direction, shuffle its groundtruth mos to get the direction, or add Gaussian noise. Table~\ref{tab:axis_perturbation} reports both the isolated directional coordinate and the complete amplified readout. Random and shuffled axes are substantially weaker, whereas a noisy version of the learned direction remains close to the original. The useful signal is therefore direction-specific but tolerant to moderate estimation error.

\begin{table}[h]
    \centering
    \caption{Quality-direction perturbation. Each entry is SRCC/PLCC.}
    \label{tab:axis_perturbation}
    \small
    \begin{tabular}{lcccc}
        \toprule
        \multicolumn{5}{c}{\textit{(a) Directional coordinate only}} \\
        \cmidrule(lr){1-5}
        Axis & KonIQ & LIVEC & KADID & LIVE \\
        \midrule
        Random & .054/.165 & .253/.291 & .068/.105 & .057/.293 \\
        Shuffled & .441/.480 & .408/.418 & .518/.527 & .604/.631 \\
        Ours & \textbf{.659/.697} & \textbf{.670/.704} & \textbf{.660/.665} & \textbf{.819/.832} \\
        Ours + noise $(\sigma=0.3)$ & .652/.694 & .668/.702 & .659/.664 & .817/.831 \\
        \bottomrule
    \end{tabular}

    \vspace{0.5em}
    \begin{tabular}{lcccc}
        \toprule
        \multicolumn{5}{c}{\textit{(b) Complete amplified readout}} \\
        \cmidrule(lr){1-5}
        Axis & KonIQ & LIVEC & KADID & LIVE \\
        \midrule
        Random & .664/.739 & .727/.750 & .513/.538 & .797/.793 \\
        Shuffled & .668/.745 & .684/.728 & .565/.584 & .805/.797 \\
        Ours & \textbf{.757/.809} & .777/.813 & \textbf{.674/.681} & \textbf{.881/.884} \\
        Ours + noise $(\sigma=0.3)$ & .753/.807 & \textbf{.777/.813} & .672/.680 & .879/.875 \\
        \bottomrule
    \end{tabular}
\end{table}

\subsection{Source-Distortion Diversity}

\begin{figure}[h]
    \centering
    \includegraphics[width=0.6\linewidth]{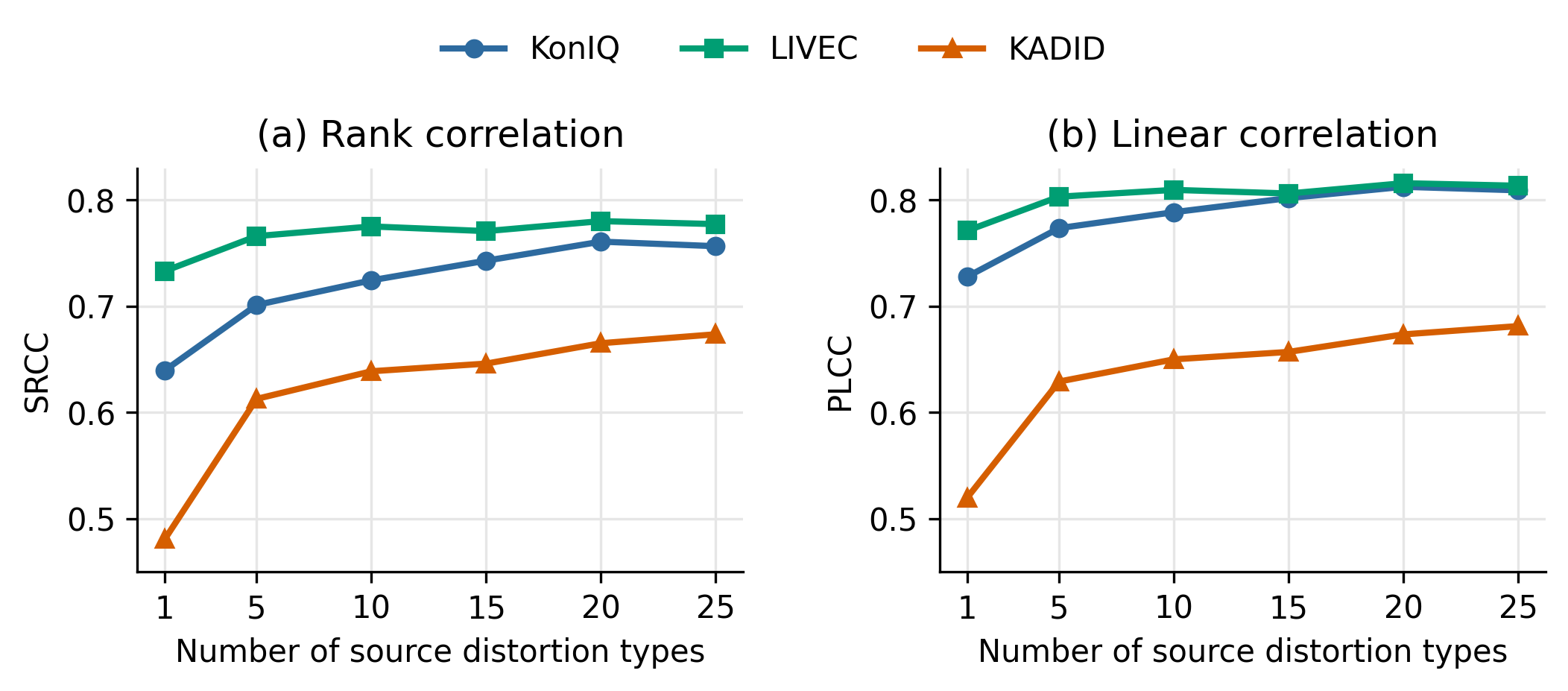}
    \caption{Effect of source-distortion diversity. Performance improves rapidly as the source bank covers more degradation types and becomes stable around the full bank.}
    \label{fig:distortion_diversity}
\end{figure}

Figure~\ref{fig:distortion_diversity} varies the number of KADIS distortion types used to construct the prior. Transfer improves rapidly when moving from one distortion to a diverse source set and becomes stable at approximately 15--25 types. This behavior is consistent with diverse source degradations reducing the influence of a single distortion-specific factor.

\subsection{Distortion-Specific and Shared Sensitivity}

\begin{figure}[t]
    \centering
    \includegraphics[width=0.8\linewidth]{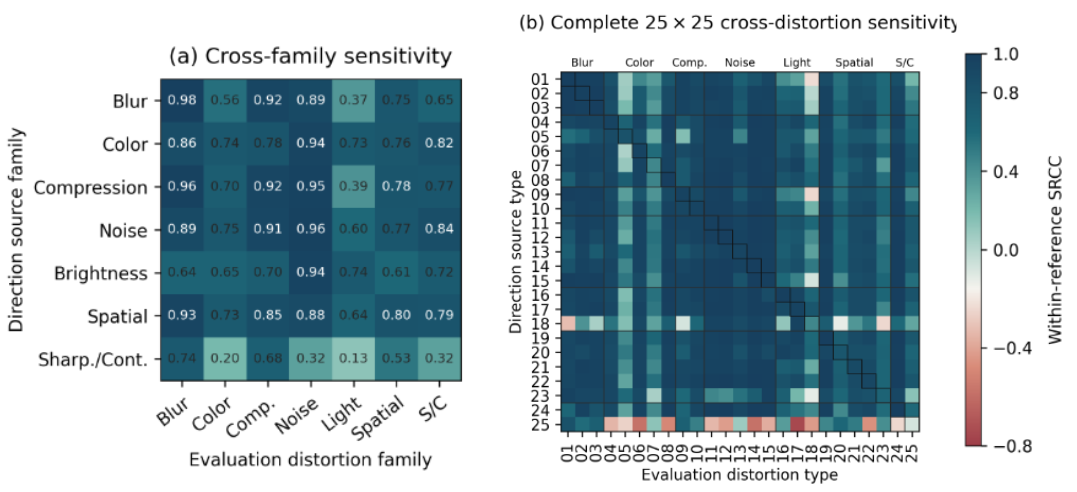}
    \caption{Distortion-specific and shared sensitivity measured by within-reference severity SRCC. (a) Sensitivity aggregated over seven distortion families. (b) Complete matrix for 25 direction-source and evaluation-distortion pairs; outlined diagonal cells denote matched distortions, and dark separators mark family boundaries. The diagonal tendency reflects distortion-specific cues, whereas substantial off-diagonal responses reveal transferable perceptual structure.}
    \label{fig:cross_distortion_heatmaps}
\end{figure}

The complete $25\times25$ analysis constructs a direction from each KADID-10K distortion type and evaluates its severity ordering on every other type. Figure~\ref{fig:cross_distortion_heatmaps} visualizes the grouped and complete matrices, while Table~\ref{tab:cross_distortion_sensitivity} summarizes the primary SRCC results. A matched direction is stronger on average than an unmatched direction, but the multi-distortion directions are more reliable across the complete bank. In particular, the direction obtained by averaging all 25 distortion-specific directions attains the highest mean sensitivity and avoids near-zero responses under the recorded threshold. Thus, the matrix contains both type-specific diagonal structure and broadly transferable off-diagonal structure.

\begin{table}[h]
    \centering
    \caption{Summary of the $25\times25$ distortion-direction sensitivity matrix. Sensitivity is within-reference severity SRCC. Hit@1 measures how often the matched direction is the strongest among all single-distortion directions.}
    \label{tab:cross_distortion_sensitivity}
    \small
    \begin{tabular}{lc}
        \toprule
        Diagnostic & Result \\
        \midrule
        Matched-direction mean & 0.852 \\
        Cross-distortion mean & 0.748 \\
        Matched direction Hit@1 / mean rank & $12/25$ / $4.68$ \\
        Global pooled direction mean & 0.846 \\
        Mean of 25 directions & \textbf{0.868} \\
        Text quality direction mean & 0.599 \\
        \bottomrule
    \end{tabular}
\end{table}

\paragraph{Distortion-Wise Transferability.}
We further evaluate the complete MOS-free KADIS quality
prior across all 25 distortion types of KADID-10K,
with 405 images per type. Unlike the preceding
25$\times$25 direction-sensitivity analysis, the same
source-derived direction is used for every target
distortion without type-specific adjustment.

\begin{table}[t]
\centering
\caption{\textbf{Distortion-wise quality prediction
on KADID-10K.} SRCC is reported for the complete
dataset and two representative distortion types.
The same fixed KADIS direction improves all
25 distortion categories.}
\label{tab:distortion_wise_transfer}
\small
\setlength{\tabcolsep}{8pt}
\begin{tabular}{lccc}
\toprule
\textbf{Evaluation} &
\textbf{Frozen CLIP} &
\textbf{Ours} &
$\boldsymbol{\Delta}$\textbf{SRCC} \\
\midrule
Overall KADID-10K
& .4739 & \textbf{.6737} & +.1998 \\
Color quantization
& -.2132 & \textbf{.4343} & +.6475 \\
Contrast change
& .0877 & \textbf{.1996} & +.1119 \\
\bottomrule
\end{tabular}
\end{table}

As shown in Table~\ref{tab:distortion_wise_transfer},
the fixed quality prior improves SRCC on all 25
distortion types, including challenging color-
and contrast-related degradations.
This demonstrates that the improvement is not
restricted to a small subset of target distortions.

\paragraph{Source-Distortion-Type Ablation.}
To examine whether the extracted direction relies
on particular source distortions, we consider two
complementary constructions: (1) \emph{single-type},
using only one of the 25 source distortion types;
and (2) \emph{leave-one-type-out}, excluding one
type while retaining the remaining 24.
All directions follow the same MOS-free
pristine-affinity construction.

\begin{table}[t]
\centering
\caption{\textbf{Source-distortion-type ablation.}
The last column counts single-type source
directions that improve SRCC over frozen CLIP.
All evaluations are performed without
target-domain adaptation.}
\label{tab:source_type_ablation}
\small
\setlength{\tabcolsep}{7pt}
\begin{tabular}{lccc}
\toprule
\textbf{Target} &
\textbf{Frozen} &
\textbf{Full Source} &
\textbf{Improved Types} \\
\midrule
KonIQ & .6452 & \textbf{.7565} & 23/25 \\
LIVEC & .7181 & \textbf{.7773} & 22/25 \\
BID   & .7568 & \textbf{.7873} & 22/25 \\
\bottomrule
\end{tabular}
\end{table}

Table~\ref{tab:source_type_ablation} shows that
20 of the 25 single-type directions improve
all three authentic datasets simultaneously.
Furthermore, in the leave-one-type-out setting,
the resulting directions maintain cosine
similarities of 0.9929--0.9999 with the full
source direction, with a maximum absolute
SRCC change of only 0.0066.

These results indicate that the transferable
quality prior is not dominated by any individual
source distortion type. Instead, diverse source
degradations provide a stable estimate of
quality-related information shared across domains.

\subsection{Source-Domain Composition}

\begin{figure}[h]
    \centering
    \includegraphics[width=\linewidth]{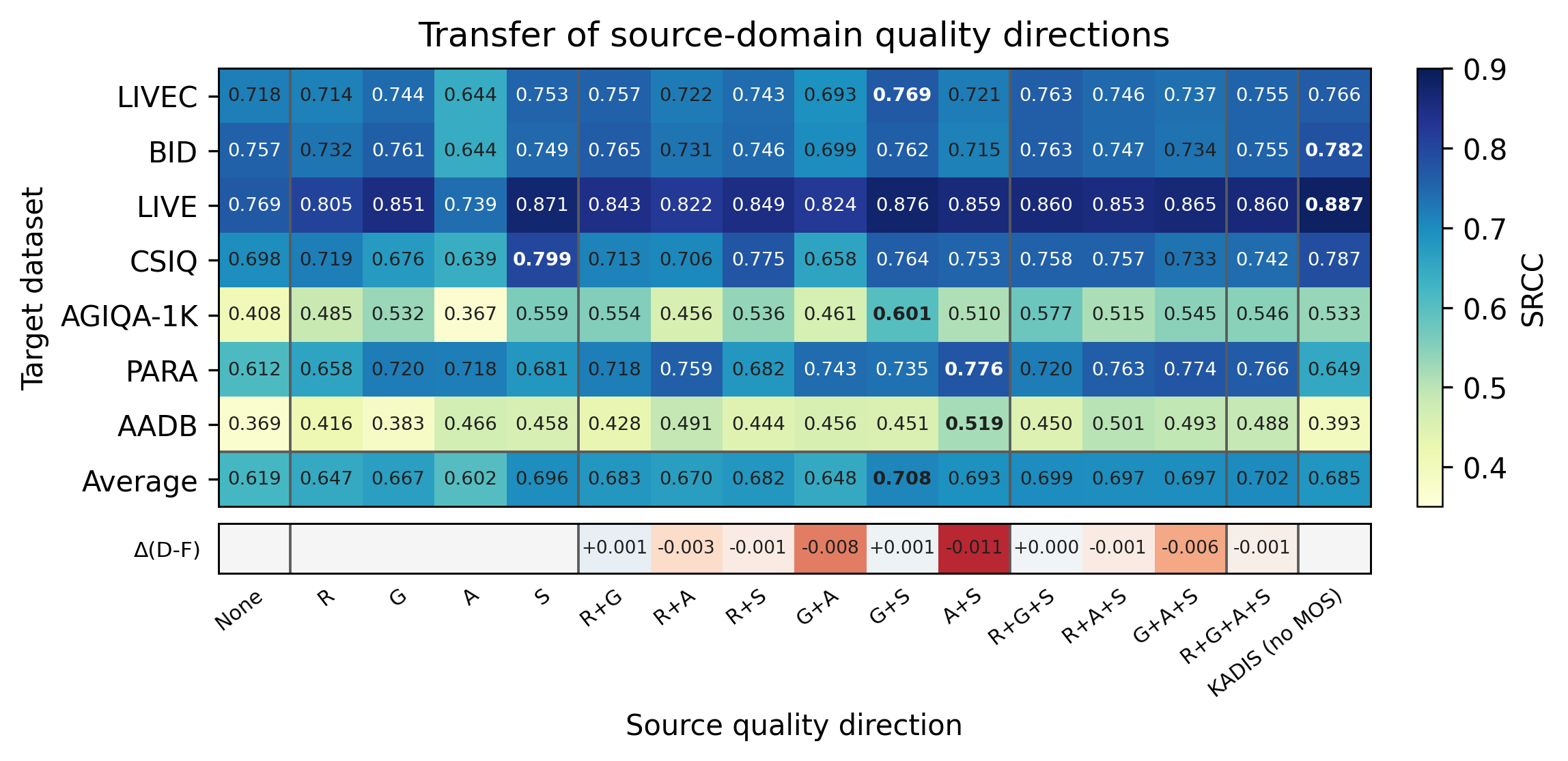}
    \caption{Source-domain composition ablation under a common exploratory protocol. The main heatmap reports SRCC using direction-level aggregation for multi-source priors; the bottom band gives the mean $\Delta(\mathrm{D}-\mathrm{F})$, where positive values favor direction aggregation over feature aggregation. Single-source priors have no aggregation difference. Bold values are target-wise maxima.}
    \label{fig:source_direction_transfer}
\end{figure}

We study how the source-domain composition affects the extracted quality prior. Four complementary sources are considered: authentic images from KonIQ-10K (R), AIGC images from AGIQA-3K (G), aesthetic images from AVA (A), and synthetically distorted images from KADID-10K (S). Figure~\ref{fig:source_direction_transfer} reports the complete target-free source-composition ablation, including individual sources, all source pairs, three-source combinations containing the synthetic source, and the four-source combination. To keep the comparison compact, the horizontal axis lists the source quality directions, the main heatmap uses direction-level aggregation for each multi-source prior, and the bottom $\Delta(\mathrm{D}-\mathrm{F})$ band reports its mean difference from feature-level aggregation. The no-MOS KADIS direction is included as a separate reference. The target-aware 1:9 in-domain direction is excluded here and reported separately in the extension experiments. The readout used in this diagnostic differs from the complete main-table configuration, so comparisons should be made within the figure.

The results reveal both domain preference and cross-domain complementarity. The synthetic source is the strongest individual source for objective IQA, while the aesthetic source is less effective overall but improves the aesthetic targets. Combining AIGC and synthetic sources gives the highest average SRCC of $.708$, whereas adding all four sources yields $.702$--$.703$. Thus, improvement is not monotonic in the number of sources; compatible source information matters more than source count alone. Feature and direction aggregation are also close on average ($.691$ versus $.688$), supporting direction averaging as the simpler multi-source implementation. Notably, the no-MOS KADIS prior remains competitive at $.685$ without using source quality annotations.

\subsection{Hyperparameter Sensitivity and Injection Location}

\begin{figure}[t]
    \centering
    \includegraphics[width=\linewidth]{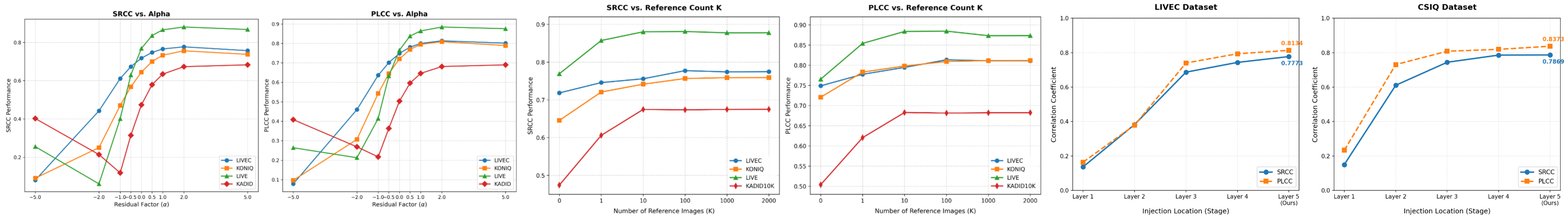}
    \caption{Sensitivity to amplification strength, source-reference count, and injection location.}
    \label{fig:hyperparameter_sensitivity}
\end{figure}

Figure~\ref{fig:hyperparameter_sensitivity} varies the amplification factor and source-reference count over broad ranges. A moderate positive $\alpha$ consistently improves the frozen baseline, while excessively large values gradually trade semantic discrimination for quality sensitivity. Most of the source-size gain is already obtained with 10 references, and performance is stable around the default $R=100$. Importantly, $\alpha=2$ and $R=100$ are fixed across all target datasets and are not the per-dataset optima; several synthetic and algorithmic datasets continue improving at larger $\alpha$. An injection-location sweep further shows that applying the update closer to the final CLIP representation is consistently stronger than injecting it into earlier stages, which supports the proposed feature-level intervention.

\subsection{Spatial Granularity and Token-Level Amplification}
\label{app:spatial_amplification}

Our original RN50 injection-location analysis
(Fig.~9(c)) examines quality-direction amplification
at different intermediate spatial stages.
Earlier-stage interventions consistently underperform
the final readout-level intervention.
However, these experiments do not explicitly
distinguish global and spatial tokens.

To further investigate spatial granularity, we conduct
a controlled experiment using frozen CLIP ViT-B/16.
All target images are evaluated at their original
full resolution, without cropping, resizing,
or letterboxing, preserving native-resolution
distortion information.

We compare six configurations:
(1) \emph{Frozen ViT}, without amplification;
(2) \emph{Text-only}, with source-derived text
calibration;
(3) \emph{Final CLS}, applying our original
amplification to the final image embedding;
(4) \emph{Intermediate CLS}, amplifying only the
CLS token before the final Transformer block;
(5) \emph{Intermediate Patch}, amplifying only
spatial patch tokens at the same location; and
(6) \emph{Intermediate CLS+Patch}, jointly
amplifying both token groups.

All quality directions are constructed exclusively
from MOS-free KADIS source references using the
original pristine-affinity-based anchor selection.
Intermediate CLS and patch directions are estimated
from their corresponding frozen token representations.
The shared patch direction is obtained by aggregating
source high-minus-low contrasts across spatial
positions. All variants share the same frozen backbone
and full-resolution preprocessing, use fixed
$\alpha=2$, and apply consistent source-derived
text calibration for enhanced configurations.
No target-domain data or annotations are used
for direction estimation or adaptation.

\begin{table}[t]
\centering
\caption{\textbf{Full-resolution token-level
amplification with frozen CLIP ViT-B/16.}
Each entry reports SRCC/PLCC. Intermediate
interventions are applied immediately before
the final Transformer block.}
\label{tab:vit_token_amplification}
\small
\setlength{\tabcolsep}{4pt}
\resizebox{0.8\linewidth}{!}{
\begin{tabular}{lccccc}
\toprule
\textbf{Method} &
\textbf{KonIQ} &
\textbf{LIVEC} &
\textbf{TID2013} &
\textbf{AGIQA-3K} &
\textbf{Avg.} \\
\midrule
Frozen ViT
& .5677/.5990 & .6231/.6299 & .4429/.5057
& .5821/.6309 & .5540/.5914 \\
Text-only
& .5565/.5877 & .6196/.6219 & .4375/.5028
& .5655/.6102 & .5448/.5806 \\
\textbf{Final CLS (Ours)}
& .6164/.6488 & \textbf{.6719/.6750}
& \textbf{.5382/.5895} & \textbf{.6183/.6623}
& \textbf{.6112/.6439} \\
Intermediate CLS
& .6163/.6506 & .6644/.6707 & .4882/.5444
& .6037/.6349 & .5931/.6251 \\
Intermediate Patch
& .5880/.6156 & .6094/.6064 & .4247/.4935
& .5801/.6245 & .5506/.5850 \\
Intermediate CLS+Patch
& \textbf{.6406/.6687} & .6524/.6516
& .4545/.5077 & .6005/.6295
& .5870/.6143 \\
\bottomrule
\end{tabular}}
\end{table}

Table~\ref{tab:vit_token_amplification} reveals
three observations.
First, final-feature amplification achieves the
highest average SRCC (0.6112) and PLCC (0.6439),
leading in SRCC on three of the four datasets.
This agrees with the RN50 injection-location
analysis and supports the final readout as a
stable cross-domain intervention point.

Second, patch-only amplification does not yield
systematic improvements. While it improves KonIQ
over frozen ViT, it underperforms the frozen
baseline on the other three datasets in SRCC.
Thus, enhancing intermediate spatial
representations alone does not necessarily improve
quality discrimination at the final readout.

Third, joint CLS+Patch amplification improves
KonIQ SRCC from 0.6164 to 0.6406 and PLCC
from 0.6488 to 0.6687 relative to final-feature
amplification. This suggests that spatial quality
information can complement the global CLS
representation under certain distortion
distributions. However, the improvement does
not consistently generalize across datasets.

Together, the RN50 and full-resolution ViT
experiments provide complementary evidence:
the former studies injection depth, while the
latter explicitly compares global and spatial
token interventions. The results support
final-feature amplification as a simple and
stable design without suggesting that spatial
quality modeling is inherently ineffective.

\subsection{Single-Direction versus Multidimensional
Quality Guidance}
\label{app:multidimensional_guidance}

Our method deliberately uses a single source-derived
quality direction as a compact approximation to the
partially shared quality structure.
To examine whether additional source-derived
directions improve cross-domain prediction,
we construct two multidimensional alternatives
without using target-domain data or MOS.

\paragraph{Source-Derived Subspace Construction.}
The first alternative, \emph{refPCA}, constructs
reference-specific high-minus-low quality contrasts
from individual KADIS pristine references.
The second, \emph{typePCA}, constructs
distortion-specific contrasts across the 25
source distortion types. For each distortion
type and pristine reference, high- and low-quality
anchors are estimated from the two highest-
and two lowest-affinity variants among the
five severity levels, respectively.
The contrasts are then aggregated across references.

For both alternatives, we remove components
parallel to the original global quality direction
and apply uncentered SVD to the residual contrasts.
The resulting additional axes are orthogonalized
against the original direction, forming two-
and three-dimensional quality subspaces.
All configurations retain the same frozen CLIP
backbone, fixed amplification setting, and
source-derived text calibration.

\begin{table}[t]
\centering
\caption{\textbf{Single-direction versus multidimensional
quality guidance.} All directions are constructed
exclusively from MOS-free KADIS source data.
Results report SRCC.}
\label{tab:multidimensional_quality}
\small
\setlength{\tabcolsep}{7pt}
\resizebox{0.8\linewidth}{!}{
\begin{tabular}{lccccc}
\toprule
\textbf{Method} &
\textbf{KonIQ} &
\textbf{LIVEC} &
\textbf{TID2013} &
\textbf{AGIQA-3K} &
\textbf{Avg.} \\
\midrule
Frozen CLIP
& .6452 & .7181 & .5576 & .6517 & .6432 \\
\textbf{1D (Ours)}
& \textbf{.7565} & \textbf{.7773}
& \textbf{.6610} & .7235 & \textbf{.7296} \\
2D-refPCA
& .7548 & .7663 & .6606
& \textbf{.7248} & .7266 \\
3D-refPCA
& .7336 & .7397 & .6557
& .7206 & .7124 \\
2D-typePCA
& .7048 & .7588 & .6279
& .7232 & .7037 \\
3D-typePCA
& .6911 & .7484 & .6342
& .7145 & .6971 \\
\bottomrule
\end{tabular}}
\end{table}

As shown in Table~\ref{tab:multidimensional_quality},
the original single-direction method achieves
the highest average SRCC (0.7296).
Adding a second reference-derived direction
slightly improves AGIQA-3K, but does not
consistently improve the remaining datasets.
Further increasing dimensionality generally
reduces cross-domain performance, particularly
for distortion-type-derived subspaces.

These findings do not imply that perceptual
quality is intrinsically one-dimensional.
Rather, they indicate that a single dominant
source-derived direction provides an effective
approximation under the evaluated training-free
cross-domain setting. Additional dimensions
may capture complementary quality factors,
but their contribution is not necessarily
transferable across heterogeneous target domains.

\section{Validation of Pristine-Affinity Ranking}
\label{sec:app_affinity}

\subsection{Correlation and Pairwise Ordering Agreement}
On the KADID-10K diagnostic set, pristine affinity correlates more strongly with MOS than the negative distortion level, both globally and within each reference in Table~\ref{tab:affinity_mos}. Across distortion types, affinity also yields a higher pairwise ordering accuracy. These results validate the design choice retrospectively on a separate bank with human ratings. For cross-type pairs with an MOS difference of at least $0.5$, pristine affinity achieves $85.86\%$ ordering accuracy, compared with $79.20\%$ for distortion level. Among pairs tied under the nominal level, affinity remains correct for $80.10\%$; among pairs for which the level ordering is reversed relative to MOS, affinity remains correct for $75.11\%$.

\begin{table}[h]
    \centering
    \caption{Agreement of pristine affinity and nominal distortion level with MOS.}
    \label{tab:affinity_mos}
    \small
    \begin{tabular}{lcccc}
        \toprule
        Surrogate & Global SRCC & Global KRCC & Within-ref. SRCC & Within-ref. KRCC \\
        \midrule
        $-$Distortion level & .676 & .527 & $.685\pm.028$ & $.539\pm.025$ \\
        Pristine affinity & \textbf{.771} & \textbf{.576} & $\mathbf{.784\pm.039}$ & $\mathbf{.597\pm.040}$ \\
        \bottomrule
    \end{tabular}
\end{table}

\subsection{Anchor Purity and Explained MOS Variance}

Table~\ref{tab:anchor_purity} evaluates the Top-50 and Bottom-50 anchors selected within each reference. Pristine-affinity selection creates a larger MOS separation and purer high/low sets than nominal-level selection, approaching the MOS oracle without observing MOS during construction.

\begin{table}[h]
    \centering
    \caption{Quality purity of high- and low-quality anchors on KADID-10K. $P@50$ measures agreement with the MOS-defined Top/Bottom-50.}
    \label{tab:anchor_purity}
    \small
    \begin{tabular}{lccccc}
        \toprule
        Selection & High MOS & Low MOS & Gap & $P@50_H$ & $P@50_L$ \\
        \midrule
        Distortion level & 3.798 & 2.255 & 1.543 & 70.4\% & 73.2\% \\
        Pristine affinity & 3.893 & 2.180 & 1.714 & 75.6\% & 74.4\% \\
        MOS oracle & 4.165 & 1.916 & 2.250 & 100\% & 100\% \\
        \bottomrule
    \end{tabular}
\end{table}

When both surrogates are quantized into five bins, distortion level explains $45.4\%$ of MOS variance, while global and within-reference affinity quantiles explain $56.2\%$ and $57.5\%$, respectively. The advantage of within-reference affinity further supports separating semantic content before constructing the global quality prior.




\section{Representation-Level Diagnostics}
\label{sec:app_representation}

\subsection{Directional Energy}

Figure~\ref{fig:directional_energy} in the main paper summarizes the directional-energy analysis. Table~\ref{tab:directional_energy_detail} provides the corresponding per-dataset values. The source-derived component is more prominent on the three conventional synthetic benchmarks, while the same direction remains consistently above its random control on authentic datasets. The amplified column reports its relative contribution after the default residual update.

\begin{table}[t]
    \centering
    \caption{Per-dataset directional energy (\%). The random baseline is averaged over random one-dimensional directions.}
    \label{tab:directional_energy_detail}
    \small
    \begin{tabular}{lrrrr}
        \toprule
        Dataset & Quality direction & Random direction & Amplified $(\alpha=2)$ & Ratio to random \\
        \midrule
        LIVE    & 6.96 & 0.13 & 18.72 & $54.79\times$ \\
        CSIQ    & 5.21 & 0.11 & 14.30 & $49.26\times$ \\
        TID2013 & 4.86 & 0.10 & 13.82 & $49.00\times$ \\
        LIVEC   & 0.98  & 0.08 & 3.56  & $11.93\times$ \\
        KonIQ   & 1.11 & 0.11 & 3.98  & $9.87\times$ \\
        BID     & 0.98  & 0.14 & 3.57  & $6.77\times$ \\
        FLIVE   & 0.85  & 0.09 & 3.11  & $9.16\times$ \\
        SPAQ    & 1.85 & 0.10 & 6.36  & $18.44\times$ \\
        \bottomrule
    \end{tabular}
\end{table}

\subsection{Quantitative Distortion Sensitivity}

The lower plots of Figure~\ref{fig:amplification_analysis} in the main paper visualize the response to three controlled distortion families. Table~\ref{tab:controlled_sensitivity} provides a complementary dataset-level evaluation on TID2013 and PIPAL. ``Quality coordinate'' directly reads the projection $\mathbf{f}^{\top}\mathbf{v}_q$; the other two variants use the same linear image--text quality readout before and after image-side amplification. This is therefore a mechanism diagnostic rather than the complete dual-branch method. The directional coordinate is correlated with quality on both datasets, while incorporating it through amplification gives the strongest SRCC and PLCC. The increased score standard deviation further quantifies the expanded response range observed in the controlled curves.

\begin{table}[h]
    \centering
    \caption{Dataset-level complement to the controlled distortion responses. PairAcc denotes within-reference pairwise ordering accuracy, and Std is the standard deviation of the predicted score.}
    \label{tab:controlled_sensitivity}
    \small
    \begin{tabular}{llcccc}
        \toprule
        Dataset & Readout & SRCC & PLCC & PairAcc & Std \\
        \midrule
        TID2013 & Quality coordinate & .630 & .658 & \textbf{.771} & .166 \\
        TID2013 & Frozen quality readout & .557 & .641 & .731 & .041 \\
        TID2013 & Amplified & \textbf{.657} & \textbf{.693} & .770 & .059 \\
        \midrule
        PIPAL & Quality coordinate & .285 & .308 & .625 & .133 \\
        PIPAL & Frozen quality readout & .369 & .360 & .659 & .032 \\
        PIPAL & Amplified & \textbf{.392} & \textbf{.381} & \textbf{.661} & .046 \\
        \bottomrule
    \end{tabular}
\end{table}

\subsection{Component Removal, Isolation, and Amplification}

We train no new IQA predictor in this diagnostic experiment. Instead, a fixed probe measures cross-content distortion-severity discrimination from different feature decompositions. Let $A$ be its accuracy and $A_{\mathrm{chance}}=1/3$. We define normalized quality retention as
\begin{equation}
    \operatorname{Retain}(\mathbf{f}')=
    \frac{A(\mathbf{f}')-A_{\mathrm{chance}}}
         {A(\mathbf{f})-A_{\mathrm{chance}}}\times100\%,
\end{equation}
where the original CLIP feature $\mathbf{f}$ is set to $100\%$.

Table~\ref{tab:feature_decomposition_probe} reveals an asymmetric role for the one-dimensional quality component. Removing it preserves content accuracy but reduces normalized quality retention to $51\%$; removing a random direction retains $99\%$. Conversely, the quality component alone retains $22\%$ of the original quality signal, compared with only $3\%$ for a random one-dimensional component. Amplification increases quality retention to $108\%$ while content accuracy changes from $0.956$ to $0.937$. These results directly support the description of quality as \emph{latent but underweighted}.

\begin{table}[h]
    \centering
    \caption{Feature-decomposition probe. Content chance is $0.10$ and severity chance is $1/3$.}
    \label{tab:feature_decomposition_probe}
    \small
    \begin{tabular}{lccc}
        \toprule
        Representation & Content Acc. & Severity Acc. & Quality Retention \\
        \midrule
        Original CLIP & 0.956 & 0.515 & 100\% \\
        Remove quality direction & 0.959 & 0.425 & 51\% \\
        Remove random direction & 0.956 & 0.513 & 99\% \\
        Quality direction only & 0.125 & 0.373 & 22\% \\
        Random direction only & 0.148 & 0.339 & 3\% \\
        Amplify quality direction $(\alpha=2)$ & 0.937 & \textbf{0.529} & 108\% \\
        Amplify random direction & 0.956 & 0.512 & 99\% \\
        \bottomrule
    \end{tabular}
\end{table}

\subsection{Representational Dissimilarity Structure}

\begin{figure}[h]
    \centering
    \includegraphics[width=0.7\linewidth]{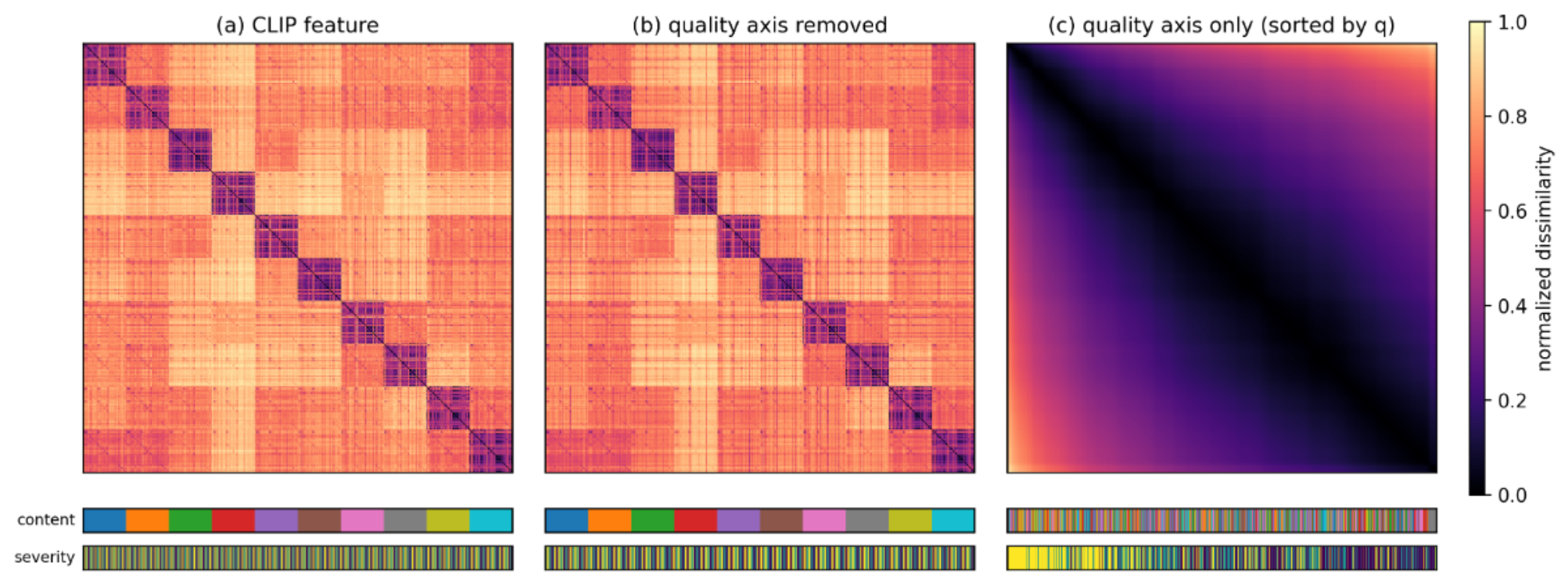}
    \caption{Representational dissimilarity matrices of the original, quality-direction-removed, and quality-direction-only features. Removing $\mathbf{v}_q$ preserves the dominant content geometry but weakens quality organization, whereas isolating $\mathbf{v}_q$ reveals stronger quality-related structure with limited semantic organization.}
    \label{fig:embedding_rdm}
\end{figure}

Representational similarity analysis provides a readout-free complement to the preceding probe~\cite{rdm}. For each feature decomposition, we construct a representational dissimilarity matrix (RDM) from pairwise feature distances and compare it with content- and quality-severity model RDMs. Table~\ref{tab:rdm} reports the resulting organization scores and similarity to the original CLIP geometry, while Figure~\ref{fig:embedding_rdm} visualizes the corresponding RDMs.

The original representation is dominated by content structure (0.48) and contains weaker quality organization (0.05). Removing $\mathbf{v}_q$ preserves content organization and most of the original geometry, but reduces quality organization to zero; removing a Brayrandom direction leaves all three measures unchanged. Conversely, $\mathbf{v}_q$ alone produces a quality-organization score of $.20$, four times that of the complete CLIP representation and twenty times that of a random direction, while retaining little content structure ($.05$). These complementary controls show that $\mathbf{v}_q$ concentrates a disproportionate amount of quality-related structure without implying complete semantic-quality disentanglement. This measure reflects organization by nominal distortion severity rather than agreement with human-rated quality; severity levels are not perceptually calibrated across distortion types.

\begin{table}[h]
    \centering
    \caption{Representational dissimilarity analysis. Content and quality organization measure agreement with the corresponding model RDMs; the final column measures agreement with the original CLIP RDM.}
    \label{tab:rdm}
    \small
    \begin{tabular}{lccc}
        \toprule
        Representation & Content organization & Quality organization & Similarity to original \\
        \midrule
        Original CLIP & 0.48 & 0.05 & 1.00 \\
        Remove quality direction & 0.50 & 0.00 & 0.96 \\
        Remove random direction & 0.48 & 0.05 & 1.00 \\
        Quality direction only & 0.05 & 0.20 & 0.14 \\
        Random direction only & 0.19 & 0.01 & 0.24 \\
        \bottomrule
    \end{tabular}
\end{table}

\subsection{Cross-Dataset Direction Geometry}

The main paper reports the aggregate alignment of directions independently constructed from several IQA datasets. Table~\ref{tab:dataset_direction_pca} provides the per-dataset projection onto the first principal direction and the energy retained by the common three-dimensional basis. Every direction retains at least $86\%$ of its energy in the same three-dimensional span, while the variation in the first-component alignment confirms that the data do not collapse to one identical axis.

\begin{table}[h]
    \centering
    \caption{Per-dataset organization of independently constructed quality directions. The basis is obtained by uncentered SVD over the seven listed directions.}
    \label{tab:dataset_direction_pca}
    \small
    \begin{tabular}{lcc}
        \toprule
        Dataset & Squared cosine with PC1 & Energy retained by top 3 \\
        \midrule
        LIVE & 0.567 & 0.939 \\
        CSIQ & 0.631 & 0.861 \\
        TID2013 & 0.626 & 0.879 \\
        LIVEC & 0.663 & 0.932 \\
        KonIQ & 0.685 & 0.925 \\
        BID & 0.696 & 0.928 \\
        FLIVE & 0.734 & 0.894 \\
        \bottomrule
    \end{tabular}
\end{table}

\begin{figure}[h]
    \centering
    \includegraphics[width=0.7\linewidth]{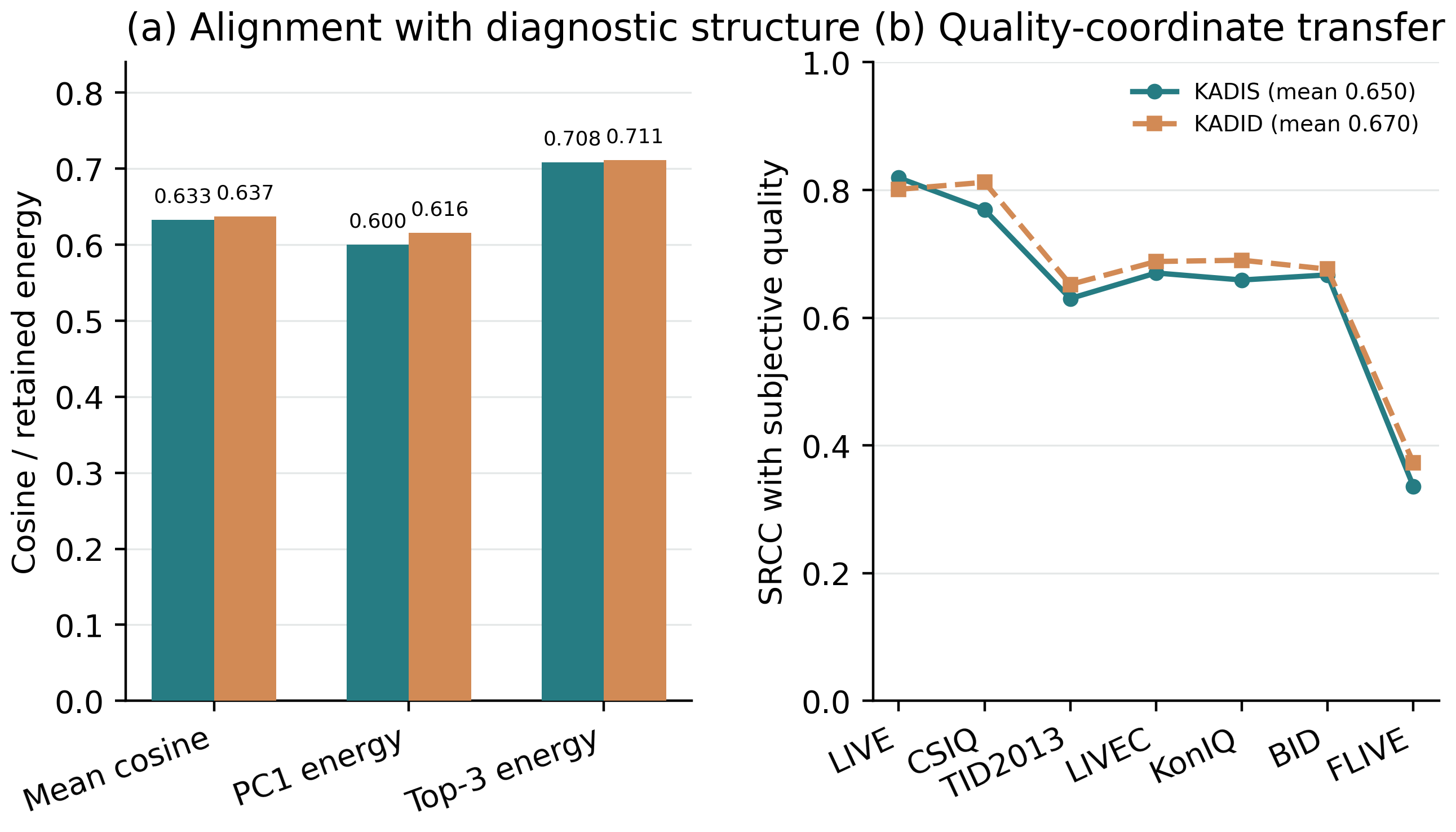}
    \caption{Held-out source directions and cross-dataset quality structure. (a) Mean signed cosine similarity to seven dataset directions, energy along the first principal component, and energy retained by the first three components of the dataset-only SVD. (b) SRCC between each unamplified source quality coordinate and subjective quality. Score polarity is harmonized so that higher denotes better quality; target annotations are used only for this post-hoc analysis.}
    \label{fig:deployed_direction_bridge}
\end{figure}

\paragraph{Relation to deployable source directions.}
We project the independently constructed KADIS and KADID source directions onto the diagnostic basis obtained from seven dataset directions, without including either source direction in the SVD. As shown in Figure~\ref{fig:deployed_direction_bridge}, the two priors exhibit nearly identical overlap with this structure: their mean cosine similarities are $.633$ and $.637$, and the first three components retain $.708$ and $.711$ of their energy, respectively, compared with approximately $.008$ for the 95th-percentile random direction. Their unamplified quality coordinates correlate positively with subjective quality across all seven datasets after harmonizing score polarity, with mean SRCC of $.650$ and $.670$. Thus, the MOS-free KADIS construction recovers a quality-oriented prior closely comparable to the MOS-guided KADID construction. We use KADIS as the default source because its diverse synthetic bank permits inexpensive construction without subjective annotations.

\section{Semantic Preservation Analysis}
\label{sec:app_semantics}

\subsection{Zero-Shot Classification under Amplification}

Figure~\ref{fig:amplification_analysis} top line in the main paper reports the complete ImageNet, VOC2007, and image--text alignment sweeps. Table~\ref{tab:semantic_preservation_detail} lists the underlying absolute measurements for reproducibility. Moderate amplification retains most semantic behavior, whereas the larger $\alpha=4$ setting reveals the expected trade-off between perceptual gain and the original CLIP geometry.

\begin{table}[h]
    \centering
    \caption{Absolute semantic-preservation measurements across amplification strengths. Cons. denotes prediction consistency with $\alpha=0$, and Cos. denotes cosine similarity between original and enhanced features.}
    \label{tab:semantic_preservation_detail}
    \scriptsize
    \setlength{\tabcolsep}{3.7pt}
    \begin{tabular}{c|cccc|cccc|cc}
        \toprule
        & \multicolumn{4}{c|}{ImageNet} & \multicolumn{4}{c|}{VOC2007} & \multicolumn{2}{c}{Image--text} \\
        $\alpha$ & Top-1 & Top-5 & Cons. & Cos. & mAP & Present Acc. & Cons. & Cos. & Matched sim. & Margin \\
        \midrule
        0.0 & 0.5630 & 0.8354 & 1.000 & 1.000 & 0.7494 & 0.8714 & 1.000 & 1.000 & 0.2256 & 0.00231 \\
        0.5 & 0.5617 & 0.8345 & 0.984 & 0.999 & 0.7453 & 0.8691 & 0.995 & 0.999 & 0.2250 & 0.00231 \\
        1.0 & 0.5598 & 0.8338 & 0.968 & 0.996 & 0.7379 & 0.8681 & 0.990 & 0.995 & 0.2241 & 0.00227 \\
        2.0 & 0.5553 & 0.8309 & 0.934 & 0.984 & 0.7113 & 0.8655 & 0.981 & 0.981 & 0.2215 & 0.00210 \\
        4.0 & 0.5408 & 0.8209 & 0.871 & 0.946 & 0.6135 & 0.8590 & 0.963 & 0.939 & 0.2142 & 0.00144 \\
        \bottomrule
    \end{tabular}
\end{table}

\subsection{Image--Text Alignment and Component Retrieval}

\begin{figure}[h]
    \centering
    \includegraphics[width=0.8\linewidth]{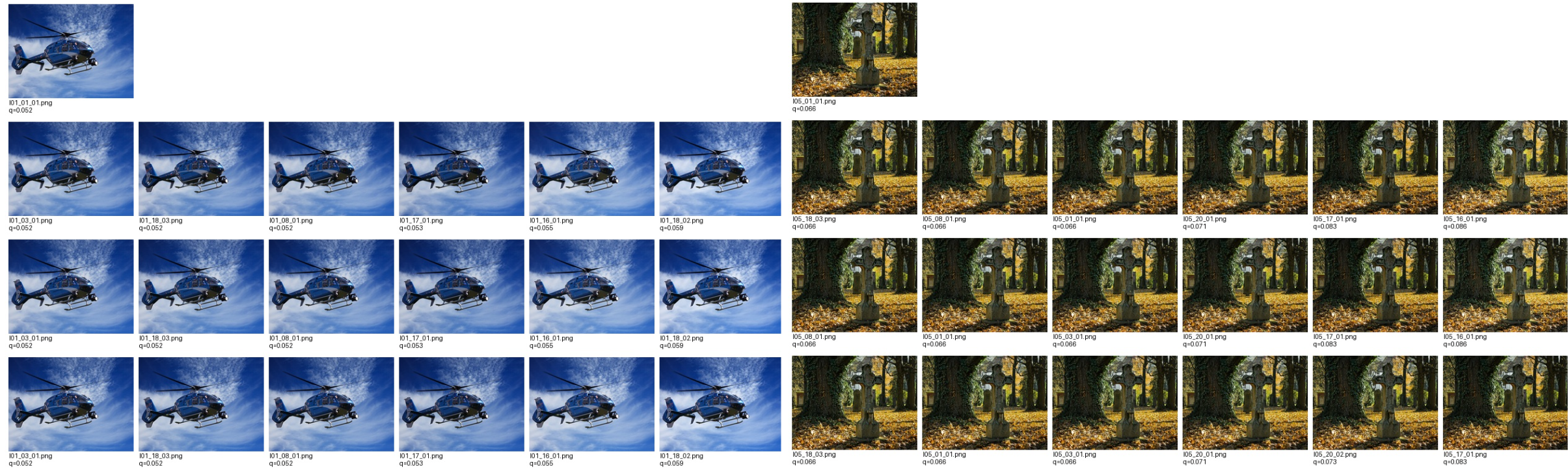}
    \caption{Retrieval behavior of the original feature and its quality-directional and orthogonal components. The examples illustrate complementary quality- and content-oriented neighborhoods without asserting complete disentanglement.}
    \label{fig:component_retrieval}
\end{figure}

For qualitative retrieval, Figure~\ref{fig:component_retrieval} shows that the one-dimensional quality component retrieves images with similar fidelity or distortion characteristics, whereas the orthogonal component retrieves semantically related content. Because a one-direction decomposition cannot strictly disentangle all semantic and perceptual factors, we use these examples as visualization rather than quantitative proof of complete separation.

\section{Computational Cost and Storage}
\label{sec:app_efficiency}

Table~\ref{tab:efficiency} reports a batch-size-one profile on an NVIDIA H20. The proposed projection and residual update require $0.231$ ms, accounting for only $2.5\%$ of total inference latency; the frozen CLIP forward remains the dominant cost. Constructing a direction from 100 references takes approximately three minutes without caching, and the final averaged prior occupies only $9.42$ KB. Since this stage is performed once, it does not affect deployment latency.

\begin{table}[h]
    \centering
    \caption{Computation profile with CLIP RN50 and batch size one.}
    \label{tab:efficiency}
    \small
    \begin{tabular}{lcc}
        \toprule
        Operation & Time & Fraction \\
        \midrule
        Test-image preprocessing & 0.782 ms & 8.4\% \\
        Frozen CLIP forward & 8.337 ms & 89.2\% \\
        Projection and residual update & 0.231 ms & 2.5\% \\
        \midrule
        End-to-end inference & 9.350 ms & 100\% \\
        Offline construction, 100 references & 2.98 min & -- \\
        Cached averaged prior & 9.42 KB & -- \\
        \bottomrule
    \end{tabular}
\end{table}

For one source reference, generating 125 distortions takes $0.380$ s, preprocessing and encoding the 126 images takes $1.329$ s, and affinity sorting and aggregation take $0.079$ s, for a total of $1.788$ s. Table~\ref{tab:offline_scaling} reports the measured linear scaling of this offline step and the two evaluated caching strategies. Storing only the averaged prior keeps the file size fixed, whereas retaining every reference-level anchor grows linearly. The measured peak memory of the CLIP forward pass is $285.43$ MB.

\begin{table}[h]
    \centering
    \caption{Offline source construction and cache scaling. ``Averaged'' stores the final source prior; ``individual'' retains every reference-level anchor.}
    \label{tab:offline_scaling}
    \small
    \begin{tabular}{rccc}
        \toprule
        References & Construction time & Averaged cache & Individual cache \\
        \midrule
        1 & 1.79 s & 9.42 KB & 9.42 KB \\
        10 & 17.88 s & 9.42 KB & 81.42 KB \\
        100 & 2.98 min & 9.42 KB & 801.42 KB \\
        1,000 & 29.80 min & 9.42 KB & 7.81 MB \\
        10,000 & 4.97 h & 9.42 KB & 78.13 MB \\
        \bottomrule
    \end{tabular}
\end{table}

\section{Qualitative Representation Analysis}
\label{sec:app_qualitative}

\subsection{Embedding Organization}
\begin{figure}[h]
    \centering
    \includegraphics[width=0.6\linewidth]{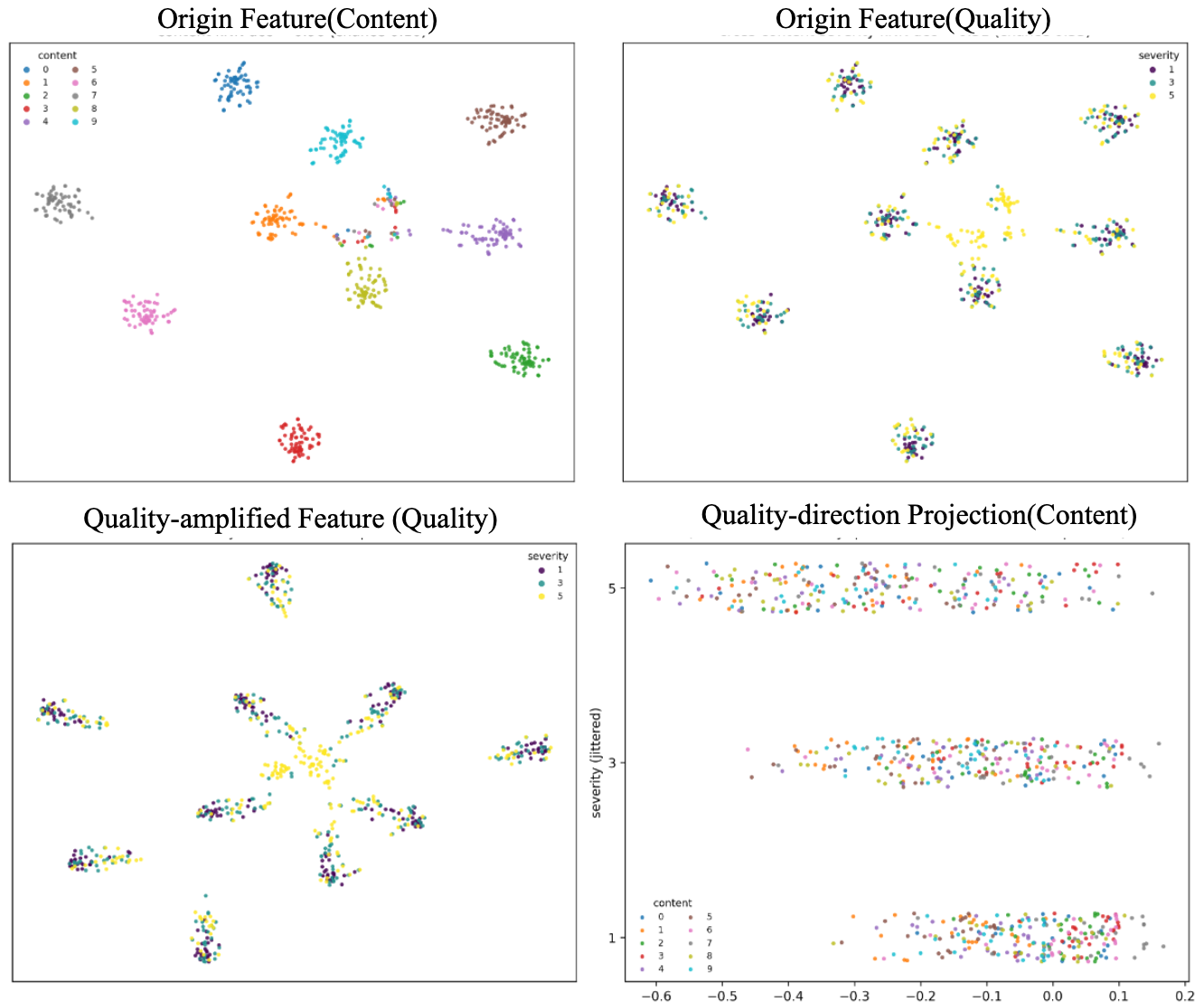}
    \caption{t-SNE visualization of original and amplified CLIP features, colored by image content and quality severity. Amplification increases quality-related separation while largely preserving the dominant semantic organization.}
    \label{fig:tsne}
\end{figure}

The t-SNE~\cite{tsne} analysis in Figure~\ref{fig:tsne} visualizes the same features by semantic content and by distortion severity before and after amplification. Amplification enlarges the quality-related separation within the pre-existing semantic organization rather than replacing that organization. The accompanying RDMs~\cite{rdm} in Figure~\ref{fig:embedding_rdm} provide a complementary view. 

\subsection{gMAD Comparisons}
\begin{figure}[h]
    \centering
    \includegraphics[width=\linewidth]{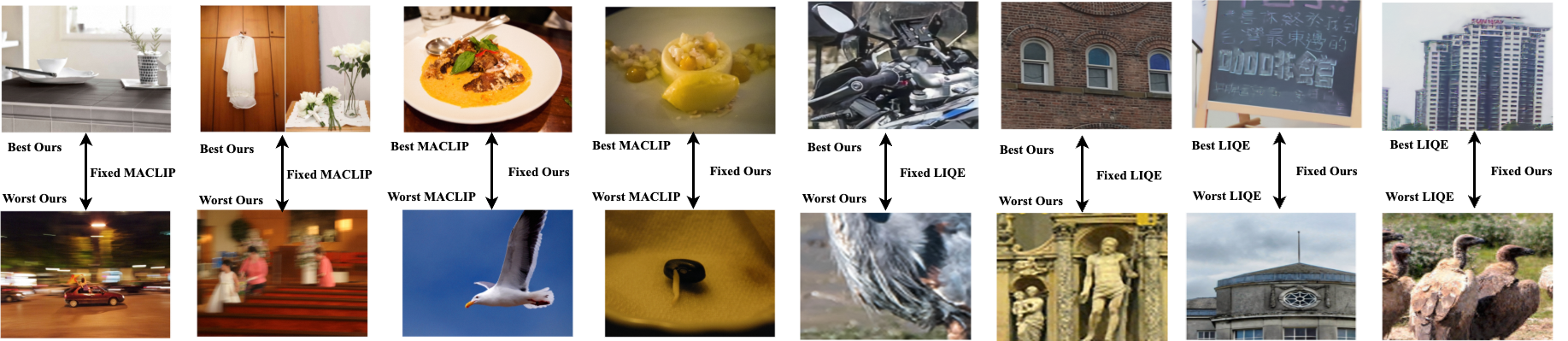}
    \caption{Representative gMAD comparisons against a training-free CLIP baseline and a source-trained IQA model. Each pair is interpreted qualitatively rather than as an aggregate benchmark.}
    \label{fig:gmad}
\end{figure}

The gMAD~\cite{gmad} study in Figure~\ref{fig:gmad} compares the proposed method with training-free MA-CLIP and KADID-trained LIQE. The selected image pairs expose differences in the quality ordering produced by image-level manipulation, a supervised quality model, and the proposed feature-level amplification. We treat these pairs as qualitative comparisons rather than as an additional aggregate benchmark.

\subsection{Spatial Response and Image--Text Matching Maps}
\begin{figure}[h]
    \centering
    \begin{minipage}[h]{0.325\linewidth}
        \centering
        \includegraphics[width=\linewidth]{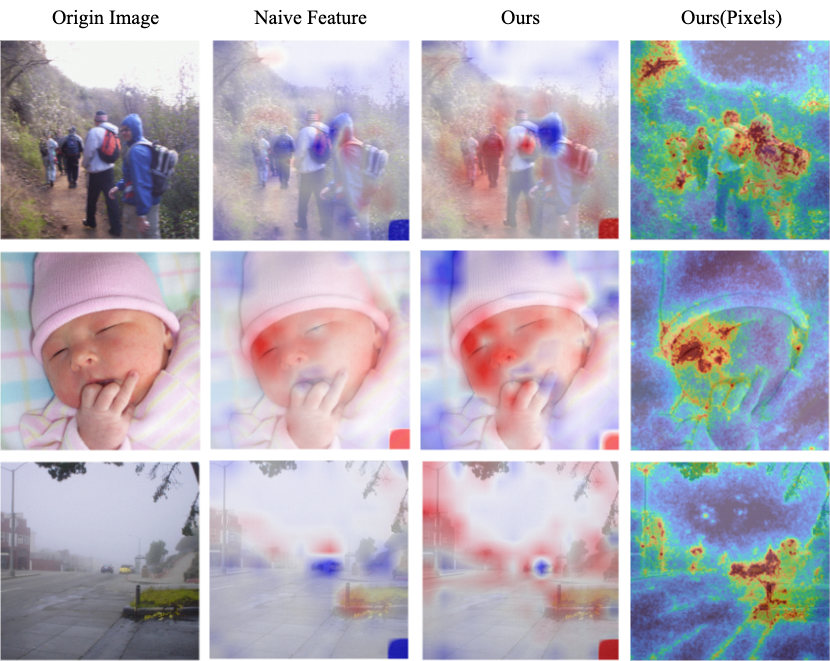}
        \textbf{(a)}
    \end{minipage}
    \hfill
    \begin{minipage}[h]{0.650\linewidth}
        \centering
        \includegraphics[width=\linewidth]{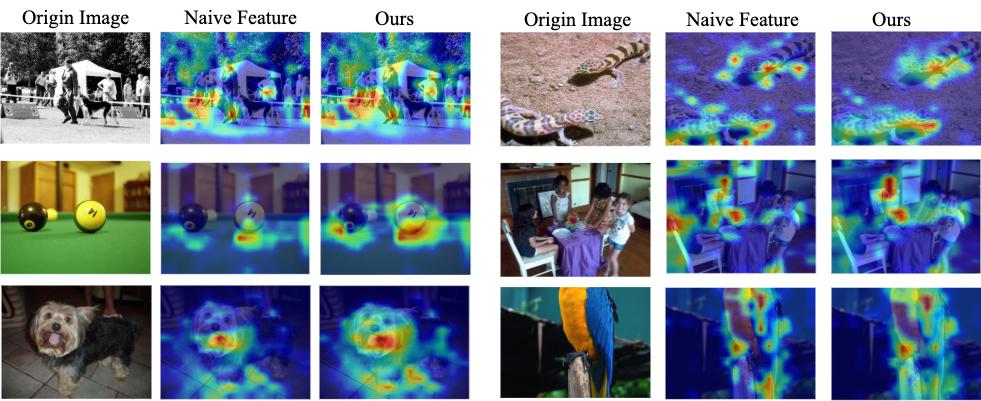}
        
        \textbf{(b)}
    \end{minipage}
    \caption{Complementary spatial diagnostics before and after feature amplification. (a) Gradient-based responses visualize local score sensitivity. (b) Image--text matching maps visualize the spatial evidence associated with quality prompts. }
    \label{fig:spatial_response}
\end{figure}

Figure~\ref{fig:spatial_response} separates two complementary spatial diagnostics. The gradient-based response maps in left examine where the quality score is locally sensitive, whereas the image--text matching maps in panel (b) visualize the spatial evidence contributing to quality-prompt similarity. Both diagnostics cover blur, noise, compression blocks, and local generation artifacts. They provide qualitative evidence about the modified representation.

\section{Extensions Beyond Target-Data-Free IQA}
\label{sec:app_extensions}

\subsection{Target-Aware Direction Correction}

The main paper deliberately studies target-data-free deployment. As an exploratory extension, a small labeled subset from a target domain can correct the source direction, after which the remaining images are evaluated without further optimization. Table~\ref{tab:fewshot_srcc} reports SRCC/PLCC using a 1:9 reference-to-test split and correction strength $\gamma=2$. The correction is especially useful on KonIQ, FLIVE, PIPAL, and the AIGC datasets, suggesting that the source direction captures a transferable base component while a small target correction can model the residual domain-specific component. BID is a useful counterexample: its corrected direction is slightly weaker, showing that limited target supervision is not uniformly beneficial.

\begin{table}[h]
    \centering
    \caption{Target-aware direction correction. Each entry is SRCC/PLCC; the corrected variant is outside the target-data-free setting of the main paper.}
    \label{tab:fewshot_srcc}
    \scriptsize
    \resizebox{\linewidth}{!}{%
    \begin{tabular}{lccccc}
        \toprule
        Method & LIVEC & KonIQ & SPAQ & BID & FLIVE \\
        \midrule
        Frozen CLIP & .718/.749 & .645/.721 & .772/.779 & .757/.787 & .312/.443 \\
        Ours & .777/.813 & .757/.809 & .819/.825 & \textbf{.787/.824} & .381/.493 \\
        Ours + in-domain correction & \textbf{.782/.820} & \textbf{.802/.836} & \textbf{.847/.853} & .783/.819 & \textbf{.428/.529} \\
        \bottomrule
    \end{tabular}}

    \vspace{0.5em}
    \resizebox{\linewidth}{!}{%
    \begin{tabular}{lccccccc}
        \toprule
        Method & LIVE & CSIQ & TID2013 & KADID & PIPAL & AGIQA-1K & AGIQA-3K \\
        \midrule
        Frozen CLIP & .769/.765 & .698/.767 & .558/.652 & .474/.503 & .369/.374 & .522/.663 & .652/.715 \\
        Ours & .881/.884 & .787/.837 & .661/.719 & .674/.681 & .386/.408 & .606/.721 & .724/.763 \\
        Ours + in-domain correction & \textbf{.905/.905} & \textbf{.791/.841} & \textbf{.687/.733} & \textbf{.695/.700} & \textbf{.409/.429} & \textbf{.691/.783} & \textbf{.794/.841} \\
        \bottomrule
    \end{tabular}}
\end{table}

\subsection{Within-Domain Direction Estimation}

As a complementary 1:9 reference-to-test experiment, we construct the direction only from the reference split of each target dataset and evaluate on its disjoint test split. Table~\ref{tab:within_domain} reports mean SRCC/PLCC across repeated splits. These results measure how accurately the same closed-form construction can adapt when a small in-domain reference set is permitted.

\begin{table}[t]
\centering
\caption{\textbf{Within-domain direction estimation with repeated 1:9 reference-to-test splits.}
Each entry reports mean $\pm$ standard deviation of SRCC/PLCC over 15 independent splits.
For KADID-10K and PIPAL, splitting is performed at the pristine-reference level to prevent content overlap between reference and test sets.}
\label{tab:within_domain}
\small
\setlength{\tabcolsep}{4pt}
\resizebox{\linewidth}{!}{
\begin{tabular}{lccccc}
\toprule
\textbf{Method} &
\textbf{KonIQ} &
\textbf{KADID} &
\textbf{PIPAL} &
\textbf{AGIQA-3K} &
\textbf{AVA~\cite{ava}} \\
\midrule
Frozen CLIP
& $.6455_{\pm .0019}/.7211_{\pm .0018}$
& $.4716_{\pm .0053}/.5013_{\pm .0041}$
& $.3682_{\pm .0034}/.3729_{\pm .0041}$
& $.6514_{\pm .0026}/.7157_{\pm .0026}$
& $.4085_{\pm .0038}/.4308_{\pm .0038}$ \\
\addlinespace[3pt]
+ In-domain direction
& $.7720_{\pm .0133}/.8135_{\pm .0093}$
& $.6878_{\pm .0145}/.6934_{\pm .0132}$
& $.3922_{\pm .0141}/.4196_{\pm .0120}$
& $.7845_{\pm .0075}/.8534_{\pm .0035}$
& $.5128_{\pm .0222}/.5285_{\pm .0191}$ \\
\bottomrule
\end{tabular}}
\end{table}

\subsection{Aesthetic-Quality Direction Correction}

Objective fidelity and aesthetic preference are related but not identical. Table~\ref{tab:aesthetic_transfer} makes this boundary explicit. The KADIS objective-quality direction is not reliably beneficial on aesthetic datasets; an AVA-derived aesthetic direction constructed from 1,000 labeled images or an in-domain correction is required for consistent gains. The result therefore supports attribute-dependent direction construction rather than treating one objective-IQA direction as universal.

\begin{table}[h]
    \centering
    \caption{Transfer to aesthetic-quality assessment. Each entry is SRCC/PLCC. AVA and in-domain corrections use labeled reference data and lie outside the target-data-free setting.}
    \label{tab:aesthetic_transfer}
    \scriptsize
    \resizebox{\linewidth}{!}{%
    \begin{tabular}{lccccc}
        \toprule
        Method & AVA & BAID~\cite{BAID} & AADB~\cite{AADB} & TAD66K~\cite{TAD66k} & PARA~\cite{para}\\
        \midrule
        Frozen CLIP & .299/.322 & .167/.149 & .483/.500 & .204/.220 & .623/.670 \\
        KADIS direction & .267/.301 & .182/.170 & .381/.400 & .115/.148 & .637/.783 \\
        + AVA direction & .408/.430 & .174/.163 & \textbf{.552/.568} & \textbf{.309/.331} & .745/.776 \\
        + in-domain direction & \textbf{.408/.430} & \textbf{.330/.313} & .530/.542 & .286/.307 & \textbf{.783/.818} \\
        \bottomrule
    \end{tabular}}
\end{table}

\subsection{Compatibility with Parameter-Efficient Training}

We further insert the quality prior into a CLIP-IQA+ pipeline trained on KonIQ-10K. This experiment lies outside our training-free setting and instead tests whether directional amplification remains useful when combined with supervised prompt adaptation.

\begin{table}[h]
    \centering
    \caption{Compatibility of different feature priors with a KonIQ-trained CLIP-IQA+ pipeline under our preprocessing protocols. Each entry is SRCC/PLCC.}
    \label{tab:training_extension}
    \small
    \begin{tabular}{lcccc}
        \toprule
        Method & KonIQ & LIVEC & SPAQ & BID \\
        \midrule
        CLIP-IQA+ & .848/.876 & .805/.833 & .862/.863 & .808/.828 \\
        CLIP-IQA+ + MA-CLIP prior & .821/.857 & .782/.815 & .837/.841 & .787/.809 \\
        CLIP-IQA+ + Ours & \textbf{.856/.884} & \textbf{.807/.837} & \textbf{.867/.869} & \textbf{.813/.833} \\
        \bottomrule
    \end{tabular}
\end{table}

As shown in Table~\ref{tab:training_extension}, our prior improves CLIP-IQA+ on all four datasets and the three cross-dataset tests. In contrast, the MA-CLIP~\cite{maclip} prior reduces performance throughout. This contrast suggests that the limitation of cosine-based quality prediction cannot be explained generally by discarded feature magnitude alone: if magnitude omission were the dominant transferable cause, its correction would be expected to benefit, or at least remain stable in, the CLIP-IQA+ pipeline. We do not interpret this result as invalidating MA-CLIP in its original setting; rather, it shows that magnitude awareness is not a universally compatible remedy. The consistent gains from our prior instead support the broader applicability of explicitly identifying and amplifying a quality-relevant direction across both frozen and trainable readouts.

Table~\ref{tab:layerwise_training} further compares a trainable layer-wise version with standard supervised IQA models under the recorded KonIQ-10K training protocol. We follow the CLIP-IQA+ KonIQ-10K training and evaluation protocol in full, replacing only the model. The 4,869 trainable parameters comprise quality-direction vectors at RN50 layers 1--4 and the final image embedding ($256+512+1024+2048+1024=4864$ parameters), plus five scalar amplification factors. Both CLIP encoders and the text anchors remain frozen; only these direction vectors and amplification factors are optimized under the CLIP-IQA+ training protocol. These numbers are presented only as an extension: the main method and claims remain training-free.

\begin{table}[h]
    \centering
    \caption{Layer-wise trainable extension under KonIQ-10K supervision. Each entry is SRCC/PLCC.}
    \label{tab:layerwise_training}
    \small
    \begin{tabular}{lcccc}
        \toprule
        Method & Trainable parameters (MB) & KonIQ & LIVEC & SPAQ \\
        \midrule
        DBCNN & 15.30 & .903/.919 & .756/.774 & .847/.854 \\
        MANIQA & 135.75 & .893/.913 & \textbf{.826/.840} & .817/.814 \\
        MUSIQ & 27.10 & .865/.896 & .789/.829 & .848/.860 \\
        CLIP-IQA+ & 0.08192 & .885/.901 & .771/.811 & .847/.853 \\
        Ours (layer-wise) & \textbf{0.04869} & \textbf{.910/.923} & .811/.831 & \textbf{.854/.861} \\
        \bottomrule
    \end{tabular}
\end{table}

The layer-wise variant uses $0.04869$ MB of trainable parameters, $94.1\%$ fewer than CLIP-IQA+, while improving its results on all three evaluations. It also achieves the best KonIQ-10K and SPAQ results in this comparison, whereas MANIQA remains stronger on LIVEC. This provides complementary evidence that the proposed guidance can serve as a lightweight trainable component without changing the scope of the main training-free method.

\subsection{Coordinate-Aware Feature Enhancement Beyond IQA}
More interestingly, our method is not restricted to IQA. We instantiate the same direction discovery and amplification template for anomaly detection~\cite{visa, bergmann2019mvtec} using flawless/defective anchors and for AIGC detection~\cite{dda,bfree,wildrf,SynthWildX} using real/generated anchors. As shown in Table~\ref{tab:beyond_iqa}, the resulting plug-and-play intervention consistently strengthens the corresponding frozen CLIP readout without modifying or retraining the backbone. Together, these results suggest a broader perspective: task-relevant information may already be encoded in foundation representations but under-emphasized by their native similarity geometry, and lightweight subspace reweighting offers a simple mechanism for exposing such latent properties. For anomaly detection, we construct score with the prompts ``flawless \{class\}'' and ``defective \{class\}.'' For AIGC detection, we use  $\alpha=1$, and ensembles of five real-photo and five AI-generated-image discribed prompts. No detector backbone is updated in either experiment.

\begin{table}[h]
    \centering
    \caption{Preliminary extensions beyond IQA. Anomaly detection reports AUC; AIGC detection reports AUC/accuracy.}
    \label{tab:beyond_iqa}
    \small
    \resizebox{0.8\linewidth}{!}{%
    \begin{tabular}{lcccccc}
        \toprule
        Method & ViSA & MVTec & DDA-COCO & B-Free & Wild-RF & SynthWildX \\
        \midrule
        Naive CLIP & .607 & .731 & .522/.326 & .615/.700 & .889/.829 & .823/.795 \\
        Directional amplification & \textbf{.618} & \textbf{.742} & \textbf{.525/.382} & \textbf{.759/.769} & \textbf{.961/.902} & \textbf{.924/.881} \\
        \bottomrule
    \end{tabular}}
\end{table}






\section{Limitations and Future Directions}
\label{sec:app_limitations}

\begin{figure}[h]
    \centering
    \includegraphics[width=0.5\linewidth]{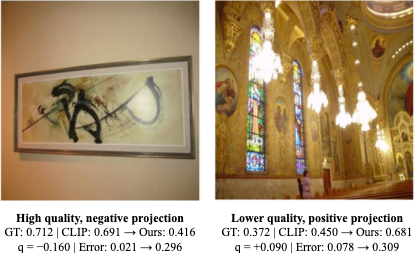}
    \caption{Two representative failure modes of directional amplification. A negative quality coordinate causes a high-quality image to be underestimated, while a positive coordinate causes a lower-quality image to be overestimated.}
    \label{fig:failure_cases}
\end{figure}

Our method deliberately uses one source-derived direction as a simple approximation to a richer, partially domain-dependent quality structure. The cross-dataset analysis assigns substantial energy to the second component, and the source-replacement study shows that no source is optimal for every target. The $25\times25$ distortion analysis further records weak sensitivity for several color- and contrast-related settings, while the gain on the algorithmically distorted PIPAL set is smaller than on conventional synthetic datasets.  Moreover, an objective-quality direction does not directly solve aesthetic assessment, and a global pooled feature may under-represent localized defects. The two representative failures in Figure~\ref{fig:failure_cases} expose a symmetric limitation of the fixed linear update. A high-quality image with a negative quality coordinate is pushed toward lower predicted quality, whereas a lower-quality image with a positive coordinate is pushed upward. In both cases, the original CLIP rank is relatively close to the ground truth, but amplification magnifies the incorrect projection sign rather than correcting it. These examples illustrate the sample-level failure mechanism without attributing it to a specific visual category; sample-adaptive confidence control or multiple complementary directions may provide more flexible alternatives.

The direction also depends on anchor quality. MOS-guided anchors are often stronger when reliable ratings are available, whereas pristine affinity is inexpensive but remains an imperfect surrogate. The primary evidence is restricted to similarity-based scoring in frozen CLIP; the other backbones and non-IQA tasks are exploratory. Natural next steps are therefore to learn a compact multi-direction basis, adaptively mix source directions, apply guidance to spatial tokens, improve the no-MOS fidelity surrogate, and test whether the same principle extends to explanatory multimodal outputs.

\section{Reproducibility and Evaluation Protocol}
\label{sec:app_reproducibility}

\subsection{More Detail Data Source Information and Protocols}


We report Spearman rank-order correlation coefficient (SRCC) and Pearson linear correlation coefficient (PLCC). The same source-derived direction, prompt ensemble, and amplification factor are applied to every target dataset. No target image or target annotation is used for direction construction, model selection, or hyperparameter selection. Our default variant, \textit{Ours-KADIS}, uses pristine--distortion affinity to construct anchors without MOS. The complementary \textit{Ours-KADID} variant uses the high- and low-MOS ends of KADID-10K to measure the benefit of source supervision and is not evaluated on KADID-10K itself. Both variants require no parameter optimization at deployment. 

\paragraph{Source--Target Overlap Audit.}
To examine potential overlap between the synthetic
source and evaluation datasets, we compare 100
sampled KADIS pristine references against
81 KADID-10K and 200 PIPAL pristine references.
We examine exact file matches, pixel-identical
images, and perceptual-hash (pHash) near-duplicates
using a Hamming-distance threshold of 6.
No matches are identified under any of these
criteria. This audit provides additional evidence
against source--target content leakage in the
examined reference sets.

For the synthetic-to-authentic comparison, we report only the common target intersection of LIVEC, KonIQ-10K, and BID and transcribe competing results from their published comparison tables rather than reimplementing them. Traditional, CLIP-IQA+, and established cross-domain rows follow SynDR-IQA~\cite{syndriqa} and PreSTA~\cite{PreSTA}; GDCIQA~\cite{gdciqa} is taken from its original AAAI paper. The VLM and reasoning rows follow Tool-IQA~\cite{tooliqa}, its VisualQuality-R1~\cite{visualqualityr1} row is the Qwen3 reproduction reported by Tool-IQA. The \emph{Target} column indicates whether target-domain information is accessed before evaluation. The access type is method-dependent: conventional UDA methods use unlabeled target images, whereas the main PreSTA-S comparison estimates its target preference representation from full-set target features and quality labels before selecting a target-specific source subset. Ours-KADID uses the KADID MOS only to construct the closed-form source direction, while Ours-KADIS is separately marked as the MOS-free KADIS construction; neither variant accesses target images or labels. The broader training-free baselines are reproduce under the same test protocol of our methods.

\subsection{More Implementation details}

The default backbone is RN50 and all of its parameters remain frozen. To preserve distortion evidence, we do not apply the standard center crop. An image is converted to RGB and retains its original aspect ratio; if its shorter side exceeds 448 pixels, the shorter side is resized to 448 using Lanczos interpolation. The resulting tensor is normalized with the original CLIP statistics. The attention-pooling positional term is omitted to support variable-resolution inputs, following the same implementation in all baselines~\cite{clipiqa, maclip} and variants. For each image $x$, the encoder output is $\ell_2$-normalized. The positive and negative text prototypes are constructed by averaging the individually normalized prompt features and normalizing the average again. The enhanced text contrast and the source direction are cached once, so inference on a target image requires only one frozen image-encoder pass and a quality-directional residual update.

The target-data-free IQA experiments in Sec.~\ref{sec:exp_setup} evaluate each target benchmark in full, without a target-domain training split. The source direction and quality prompts are shared across targets, and text-anchor calibration uses $\tau_a=0.5$ throughout. For the direction-construction comparison in Table~\ref{tab:direction_construction}, the CLIP pseudo-score split uses the main method's quality prompts and selects the top- and bottom-$K$ candidates rather than applying a threshold. The distortion-level split treats levels 1--2 as high quality and levels 4--5 as low quality. The SVD control takes the leading right singular vector of the high-minus-low feature differences and orients its sign using the text quality contrast.

The controls in Appendix~\ref{sec:app_ablations} retain the main preprocessing protocol. ViT-based CLIP and SigLIP omit positional embeddings, while the For the Qwen2.5-VL-3B-Instruct feature readout in Table~\ref{tab:backbone_ablation}, we mean-pool the visual-encoder outputs and represent each quality prompt by the final-layer hidden state of its last token. We average the normalized prompt features within each quality group and score the normalized image feature by its positive-minus-negative cosine similarity, before applying our quality-direction enhancement(Table~\ref{tab:backbone_ablation}). The injection-location study constructs a direction separately at RN50 layers 1--4 and at the final attention-pooled representation (Figure~\ref{fig:hyperparameter_sensitivity}). The fusion and perturbation controls modify the image representation while keeping the text anchors fixed; concatenation duplicates the text representation to match the doubled image dimension (Tables~\ref{tab:fusion_ablation} and~\ref{tab:axis_perturbation}). In the CLIP-IQA+ compatibility comparison, MA-CLIP retains its magnitude transformation and confidence fusion; only its prompts are replaced with the CLIP-IQA+ prompts (Table~\ref{tab:training_extension}).

For the representation diagnostics in Appendix~\ref{sec:app_representation}, the feature-decomposition probe uses ten randomly sampled KADID reference contents and three distortion severities (Table~\ref{tab:feature_decomposition_probe}). The RDM analysis uses ten KADIS references, each with 25 distortion types at levels 1, 3, and 5. It compares Euclidean feature dissimilarities with content-identity and nominal-severity model matrices using Spearman correlation over their upper triangles (Table~\ref{tab:rdm}). In the semantic-preservation analysis of Appendix~\ref{sec:app_semantics}, image--text measurements use the same ImageNet-1K validation images as the classification sweep, with fixed class-text embeddings. The margin is the correct-class cosine similarity minus the largest incorrect-class cosine similarity (Table~\ref{tab:semantic_preservation_detail}). The spatial diagnostics use RN50 layer-4 gradient--activation responses for the quality coordinate and Grad-CAM of the positive-minus-negative quality-prompt score for image--text matching (Figure~\ref{fig:spatial_response}). 

For the extensions in Appendix~\ref{sec:app_extensions}, the trainable layer-wise variant learns a direction and amplification gain at each RN50 stage and at the final pooled representation while keeping the CLIP backbone frozen (Table~\ref{tab:layerwise_training}). Anomaly detection constructs a separate direction for each category from normal training images and their synthetically corrupted counterparts: ViSA uses 100 normal images per category with $\alpha=2$, and MVTec uses 50 with $\alpha=1$. For AIGC detection, real and generated anchors are drawn from the corresponding benchmark and excluded from its evaluation images. The number of anchors per class is 1,000 for DDA-COCO, 50 for B-Free, and 100 for Wild-RF and SynthWildX. We use $\alpha=1$ for DDA-COCO, B-Free, and Wild-RF, and $\alpha=2$ for SynthWildX. The AIGC accuracies in Table~\ref{tab:beyond_iqa} apply a fixed zero threshold to the generated-minus-real score.

\subsection{Source-Direction Construction}

\textbf{Distortion generation.} The original KADIS-700K dataset provides five pre-generated distorted variants per pristine reference. For our source-prior construction, we instead reimplement the established KADID-10K MATLAB distortion-generation pipeline (Lin et al., 2019) in Python and apply it to the sampled KADIS pristine references. This generates 125 distorted variants per reference (25 distortion types × 5 severity levels) on the fly. The Python implementation is included in our submitted code package. Thus, the 125 variants used in our experiments are generated using the established KADID distortion pipeline, rather than taken directly from the pre-generated KADIS distortions~\cite{lin2019kadid}. 

Candidates are sorted by cosine similarity to the pristine feature. The Top-$K$ and Bottom-$K$ feature means form reference-specific high- and low-affinity anchors, which are then averaged across references. The final direction is the normalized difference between the two global centroids. We use $K=50$ candidates at each end. The default evaluation samples $R=100$ references and repeats this process 15 times. This procedure uses the known pristine--distortion grouping but no subjective quality score.

For the complementary MOS-guided source, we encode KADID-10K and average the 2,000 highest- and 2,000 lowest-rated source features before taking their normalized centroid difference. This variant quantifies the benefit of accurate source supervision; it does not alter the target-data-free inference protocol.

Unless otherwise specified, the amplification factor is fixed to $\alpha=2$ for every target domain. Neither $R$, $K$, nor $\alpha$ is selected separately for a target dataset. Main-table KADIS results report the median over the 15 independently sampled source sets. Table~\ref{tab:sampling_std} reports the standard deviation and observed half-range over the 15 independently sampled KADIS source sets. The variation is small relative to the improvement over frozen CLIP, indicating that the result is not driven by a fortunate choice of pristine references.

\begin{table}[t]
    \centering
    \caption{Variation of SRCC/PLCC over 15 KADIS source samplings.}
    \label{tab:sampling_std}
    \small
    \begin{tabular}{lcccccc}
        \toprule
        Dataset & LIVE & CSIQ & TID2013 & KADID & PIPAL & LIVEC \\
        \midrule
        Std. & .003/.004 & .001/.002 & .001/.001 & .003/.003 & .002/.001 & .003/.007 \\
        Half-range & .003/.006 & .002/.003 & .003/.002 & .004/.003 & .004/.003 & .004/.007 \\
        \bottomrule
    \end{tabular}

    \vspace{0.5em}
    \begin{tabular}{lcccccc}
        \toprule
        Dataset & KonIQ & SPAQ & BID & FLIVE & AGIQA-1K & AGIQA-3K \\
        \midrule
        Std. & .005/.003 & .003/.002 & .004/.004 & .002/.002 & .003/.002 & .002/.002 \\
        Half-range & .004/.004 & .003/.003 & .005/.005 & .002/.002 & .006/.004 & .001/.002 \\
        \bottomrule
    \end{tabular}
\end{table}

\begin{table}[t]
    \centering
    \caption{Complete target-free results for the KADIS and KADID source directions. Each entry is SRCC/PLCC; KADID-10K is omitted for the KADID source because it is the construction dataset.}
    \label{tab:complete_source_priors}
    \scriptsize
    \resizebox{0.8\linewidth}{!}{%
    \begin{tabular}{lcccccc}
        \toprule
        \multicolumn{7}{c}{\textit{(a) Synthetic, algorithmic, and authentic benchmarks}} \\
        \cmidrule(lr){1-7}
        Source prior & LIVE & CSIQ & TID2013 & KADID & PIPAL & LIVEC \\
        \midrule
        KADIS affinity (no MOS) & .881/.884 & .787/.837 & \textbf{.661/.719} & .674/.681 & .386/.408 & .777/.813 \\
        KADID MOS & .843/.851 & \textbf{.796/.841} & .651/.712 & -- & \textbf{.402/.419} & \textbf{.781/.815} \\
        \bottomrule
    \end{tabular}}

    \vspace{0.5em}
    \resizebox{0.8\linewidth}{!}{%
    \begin{tabular}{lcccccc}
        \toprule
        \multicolumn{7}{c}{\textit{(b) Authentic and AIGC benchmarks}} \\
        \cmidrule(lr){1-7}
        Source prior & KonIQ & SPAQ & BID & FLIVE & AGIQA-1K & AGIQA-3K \\
        \midrule
        KADIS affinity (no MOS) & .757/.809 & .819/.825 & \textbf{.787/.824} & .381/.493 & .606/.721 & \textbf{.724/.763} \\
        KADID MOS & \textbf{.775/.823} & \textbf{.822/.828} & .777/.812 & \textbf{.402/.506} & \textbf{.619/.725} & .711/.756 \\
        \bottomrule
    \end{tabular}}
\end{table}

Table~\ref{tab:complete_source_priors} collects the complete target-free results of the two source constructions used in the paper. The MOS-guided KADID direction is beneficial when source ratings are available, while the KADIS affinity direction remains effective without MOS and is the default construction. Neither source is uniformly strongest, which motivates reporting both without conflating them.

\subsection{Text Prompts}

The positive prompt set for IQA is
\begin{equation}
\mathcal{P}^{+}=\{\text{``Good image''},\text{``Sharp image''},\text{``sharp edges''},
\text{``High resolution image''},\text{``Noise-free image''}\},
\end{equation}
and the negative prompt set is
\begin{equation}
\mathcal{P}^{-}=\{\text{``Bad image''},\text{``Blurry image''},\text{``blurry edges''},
\text{``Low resolution image''},\text{``noisy image''}\}.
\end{equation}
The same prompts of CLIPIQA~\cite{clipiqa} and MA-CLIP~\cite{maclip} are used for every IQA dataset.

The positive prompt set for AIGC is
\begin{equation}
\mathcal{P}^{+}=\{\text{``Real photo''},\text{``Authentic photograph''},\text{``Camera captured image''},
\text{``Natural picture''},\text{``Genuine photograph''}\},
\end{equation}
and the negative prompt set is
\begin{equation}
\mathcal{P}^{-}=\{\text{``AI generated image''},\text{``Synthetic image''},\text{``Fake image''},
\text{``AIGC image''},\text{``Computer generated picture''}\}.
\end{equation}

\subsection{Statistical Significance of Quality Improvements}
\label{app:statistical_significance}

We assess the statistical reliability of SRCC
improvements using paired bootstrap confidence
intervals and paired permutation tests.
For each dataset, we perform 1,000 image-level
bootstrap repetitions, resampling the same image
indices for frozen CLIP and our method.
We compute the SRCC difference for each
repetition and report the 95\% percentile
confidence interval.

For significance testing, we conduct 1,000
paired permutations by randomly exchanging
the two methods' predictions at the image level.
Two-sided $p$-values are computed using
the absolute SRCC difference and the
plus-one correction.

\begin{table}[h]
\centering
\caption{\textbf{Statistical significance of SRCC
improvements.} Confidence intervals are obtained
from 1,000 paired bootstrap repetitions.
$p$-values are computed using 1,000 paired
permutations.}
\label{tab:statistical_significance}
\small
\setlength{\tabcolsep}{6pt}
\resizebox{0.8\linewidth}{!}{
\begin{tabular}{lccccc}
\toprule
\textbf{Dataset} &
\textbf{Images} &
\textbf{Frozen} &
\textbf{Ours} &
$\boldsymbol{\Delta}$\textbf{SRCC (95\% CI)} &
$\boldsymbol{p}$ \\
\midrule
KonIQ
& 10073 & .6452 & .7565
& +.1113 [.1033, .1191] & .001 \\
LIVEC
& 1162 & .7181 & .7773
& +.0592 [.0422, .0764] & .005 \\
AGIQA-3K
& 2982 & .6517 & .7235
& +.0718 [.0584, .0847] & .001 \\
KADID-10K
& 10125 & .4739 & .6737
& +.1998 [.1890, .2099] & .001 \\
\bottomrule
\end{tabular}}
\end{table}

As shown in Table~\ref{tab:statistical_significance},
all evaluated datasets exhibit positive SRCC
improvements with confidence intervals excluding
zero. The paired permutation tests further support
the statistical significance of these gains.
\end{document}

%% file: math_commands.tex
\usepackage{amsmath,amsfonts,bm}

\def\eqref#1{equation~\ref{#1}}

\def\1{\bm{1}}

\DeclareMathAlphabet{\mathsfit}{\encodingdefault}{\sfdefault}{m}{sl}
\SetMathAlphabet{\mathsfit}{bold}{\encodingdefault}{\sfdefault}{bx}{n}

